\documentclass[11pt]{article}

\usepackage[preprint]{acl}

\usepackage{times}
\usepackage{latexsym}

\usepackage[T1]{fontenc}

\usepackage[utf8]{inputenc}

\usepackage{microtype}

\usepackage{inconsolata}

\usepackage{graphicx}

\usepackage{booktabs}
\usepackage{caption}
\usepackage{stfloats}
\usepackage{placeins}
\usepackage{tikz}
\usetikzlibrary{arrows.meta}
\usepackage{tcolorbox}
\tcbuselibrary{breakable}
\newtcolorbox{evaluationprompt}[1]{
    breakable,
    colback=black!2,
    colframe=black!35,
    boxrule=0.5pt,
    arc=2pt,
    left=8pt, right=8pt, top=4pt, bottom=4pt,
    title={#1},
    colbacktitle=black!8,
    coltitle=black,
    fonttitle=\small\bfseries,
    fontupper=\fontsize{9}{10}\selectfont,
    before upper={\raggedright\setlength{\parindent}{0pt}\setlength{\parskip}{0.5pt}}
}

\newcommand{\questionexample}[4]{%
  \begin{tcolorbox}[
    colback=white, colframe=black!30,
    colbacktitle=black!6, coltitle=black,
    boxrule=0.5pt, arc=1pt,
    left=8pt, right=8pt, top=6pt, bottom=6pt,
    before skip=8pt, after skip=8pt,
    title={#1}, fonttitle=\small\bfseries,
    fontupper=\small, fontlower=\small]
    \begin{minipage}[t]{0.48\linewidth}
      \raggedright\textbf{French question}\par\smallskip
      #2
    \end{minipage}\hfill
    \begin{minipage}[t]{0.48\linewidth}
      \raggedright\textbf{English translation}\par\smallskip
      #3
    \end{minipage}
    \tcblower
    \raggedright\textbf{Expected answer.} #4
  \end{tcolorbox}%
}

\usepackage{url}
\usepackage{hyperref}

\usepackage{amsmath}

\DeclareRobustCommand{\benchyes}{\tikz[baseline=-0.5ex,x=1ex,y=1ex]{%
  \draw[line width=0.65pt,line cap=round,line join=round]
    (0,0.3)--(0.3,0)--(1,0.85);}}
\DeclareRobustCommand{\benchyesbold}{\tikz[baseline=-0.5ex,x=1ex,y=1ex]{%
  \draw[line width=1.15pt,line cap=round,line join=round]
    (0,0.3)--(0.3,0)--(1,0.85);}}
\DeclareRobustCommand{\benchno}{\tikz[baseline=-0.5ex,x=1ex,y=1ex]{%
  \draw[line width=0.65pt,line cap=round]
    (0.1,0)--(0.85,0.75) (0.1,0.75)--(0.85,0);}}

\usepackage{xcolor}
\usepackage{colortbl}
\definecolor{resultheader}{HTML}{DCE6EF}
\definecolor{resultgroup}{HTML}{EEF3F7}
\newif\ifshowpapertodos
\showpapertodostrue

\title{HALBench: Evaluating Agents on a French Live Scholarly API}

\author{
  \textbf{Estelle Zheng\textsuperscript{1,2}},
  \textbf{S\'ebastien Warichet\textsuperscript{2}},
  \textbf{Emmanuel Helbert\textsuperscript{2}},
  \textbf{Christophe Cerisara\textsuperscript{1}} \\
  \textsuperscript{1}Universit\'e de Lorraine, CNRS, LORIA, France \\
  \textsuperscript{2}Alcatel-Lucent Enterprise, France \\
  \texttt{\{estelle.zheng, cerisara\}@loria.fr} \\
  \texttt{\{sebastien.warichet, emmanuel.helbert\}@al-enterprise.com}
}

\begin{document}
\maketitle
\begin{abstract}
Questions about research papers, such as how many conference papers a
laboratory published in a period, need complete paper lists and exact
numbers rather than a few relevant examples. We introduce HALBench, a
benchmark of 263 French questions that agents answer by querying the live
public API of HAL, France's national open archive. The questions ask for paper
lists, count comparisons, and ratios; nine have no matching papers. For each
question, a reference program queries HAL to collect the expected papers and
compute the answer. Because HAL records keep changing, these programs can be
rerun to update the answers, and their templates generate new questions.
On the 254 questions with matching papers, five agents answer 50.4\% to
60.6\% correctly. They do well on paper lists but answer at most 33\% of
comparisons and 15\% of ratios, and none solves any of the ten questions
requiring more than 150 papers. Most wrong paper lists contain extra papers,
which mainly enter through follow-up searches and loosely matched venues. A
human reviewer judged 11 of 12 sampled questions feasible, including
questions every agent missed. HALBench thus tests whether agents give
complete and correct answers, not just relevant ones.
\footnote{Code available at \url{https://github.com/zhngstl/halbench}.
The benchmark used in this paper is also included.}
\end{abstract}

\section{Introduction}
\label{sec:introduction}

Language-model agents can now plan, call tools, and act over several steps
\citep{yao2023react,schick2023toolformer,wang2024survey,qu2025tool}. One
growing use is academic search: finding papers, reading them, and
synthesizing evidence
\citep{he2025pasa,shi2025spar,skarlinski2024language,asai2026openscholar}.
Many questions about research papers, however, need a complete answer
rather than relevant examples. Questions such as how many papers a
laboratory published, or where, are routine in bibliometrics, which relies on
curated records of authors, venues, and institutions
\citep{priem2022openalex}.

Consider ``Did IRIT publish more at the Interact conference in 2022--2026
than in 2017--2021?'' Answering it means collecting every matching paper and
counting both periods under the same rules. All five agents we evaluate name
the right period, but only one gives both counts correctly (19 and 7). One
missing or extra paper changes a count, so both the paper list and the
numbers need checking.

Existing benchmarks cover parts of this task: finding and ranking relevant
papers, collecting sets that meet several conditions, and answering
questions over fixed scholarly databases
\citep{ajith-etal-2024-litsearch,malaviya-etal-2023-quest,banerjee2023dblpquad,auer2023sciqa}.
Tool-use benchmarks examine how agents choose and combine API calls
\citep{li-etal-2023-api,elder-etal-2026-live}. 
HALBench brings these together on a
live scholarly service, called HAL~\footnote{\url{https://hal.science/}}: agents search it themselves, and their answer must
contain the right papers and numbers consistent with them.

Live sources keep a benchmark current \citep{vu-etal-2024-freshllms,white2025livebench},
but their records change. New papers are deposited and older records are
corrected, so the answer to the same question can shift over time
\citep{jang-etal-2022-temporalwiki}. We therefore compute every reference
answer with a program rather than by hand. The program applies the
question's search rules through the HAL API, collects the expected papers,
and computes the requested numbers. Its answers are saved for scoring and
hidden from agents; rerunning it recomputes them from current records. The
same templates and programs also generate new questions with verifiable
answers.

HAL
is France's publicly supported open research archive
\citep{hal-about,hal-api-docs}. Since its users and records are largely
French, HALBench's questions and instructions are written in French, which
also extends agent evaluation beyond the mostly English setting of existing
benchmarks.

We evaluate five agents. The best answers 60.6\% of the questions with
matching papers. Three kinds of question remain hard:
\textbf{exact counts}, where agents name the right winner of a comparison
but miscount; \textbf{expanding searches}, which run one follow-up search per
author (22--56\% correct, against 82--89\% for a single dependent search);
and \textbf{large collections}, where no agent answers any of the ten
questions above 150 papers. Most wrong paper lists include papers that
should have been filtered out, and most of these enter through the
follow-up searches.

HALBench makes three contributions:
\begin{itemize}
    \item \textbf{A French benchmark on a live scholarly API:} 263 questions
    covering paper lists, count comparisons, ratios, and questions with no
    matching papers.
    \item \textbf{Reference programs and question generation:} every answer
    is computed by a program that can be rerun as HAL changes, and templates
    produce further questions with verifiable answers.
    \item \textbf{An evaluation of five agents:} we measure complete answers
    and paper overlap, and trace errors to their source using a check of all
    4,073 extra papers in wrong answers, the agents' recorded searches, and a
    human review.
\end{itemize}

\section{Related Work}
\label{sec:related-work}

Table~\ref{tab:benchmark-comparison} compares HALBench with related
benchmarks. 

\begin{table*}[t]
\centering
\small
\setlength{\tabcolsep}{4pt}
\renewcommand{\arraystretch}{1.12}
\begin{tabular*}{\linewidth}{@{\extracolsep{\fill}}p{0.31\linewidth}p{0.18\linewidth}ccccc@{}}
\toprule
\textbf{Benchmark} & \textbf{Source / setup} &
\textbf{Scholarly} & \shortstack{\textbf{Live}\\\textbf{source}} &
\shortstack{\textbf{Set}\\\textbf{answers}} &
\shortstack{\textbf{Numerical}\\\textbf{answers}} &
\shortstack{\textbf{Executable}\\\textbf{references}} \\
\midrule
LitSearch \cite{ajith-etal-2024-litsearch} & Paper corpus & \benchyes & \benchno & \benchno & \benchno & \benchno \\
RealScholarQuery \cite{he2025pasa} & Online search & \benchyes & \benchyes & \benchyes & \benchno & \benchno \\
SPARBench \cite{shi2025spar} & Online search & \benchyes & \benchyes & \benchyes & \benchno & \benchno \\
LitQA2 \cite{skarlinski2024language} & Online search & \benchyes & \benchyes & \benchno & \benchno & \benchno \\
ScholarQABench \cite{asai2026openscholar} & Index + web & \benchyes & \benchyes & \benchno & \benchno & \benchno \\
AutoResearchBench \cite{xiong2026autoresearchbench} & DeepXiv / web & \benchyes & \benchyes\textsuperscript{$\dagger$} & \benchyes & \benchno & \benchno \\
\midrule
DBLP-QuAD \cite{banerjee2023dblpquad} & DBLP snapshot & \benchyes & \benchno & \benchyes & \benchyes & \benchyes \\
SciQA \cite{auer2023sciqa} & ORKG snapshot & \benchyes & \benchno & \benchyes & \benchyes & \benchyes \\
QUEST \cite{malaviya-etal-2023-quest} & Wikipedia & \benchno & \benchno & \benchyes & \benchno & \benchno \\
Live API-Bench \cite{elder-etal-2026-live} & Database APIs & \benchno & \benchno & \benchyes & \benchyes & \benchyes \\
\midrule
\rowcolor{resultgroup}
\textbf{HALBench (ours)} & \textbf{HAL API} & \benchyesbold & \benchyesbold & \benchyesbold & \benchyesbold & \benchyesbold \\
\bottomrule
\end{tabular*}
\caption{Comparison of related benchmarks. \benchyes: feature of the task;
\benchno: outside its stated scope. Live source: automated access to a
public data service rather than a local copy. Set answers: unordered lists
of all matching records. Numerical answers: counts or other computed values.
Executable references: programs that compute the expected answers. LitQA2
and ScholarQABench are the evaluation sets of PaperQA2 and OpenScholar; for
AutoResearchBench we consider its Wide Research tasks
(\textsuperscript{$\dagger$}: web-search variant).}
\label{tab:benchmark-comparison}
\end{table*}

\paragraph{Relevant evidence versus complete sets.}
Most scholarly benchmarks reward finding good evidence. LitSearch ranks
papers for a query \citep{ajith-etal-2024-litsearch}, Qasper asks about the
content of a paper \citep{dasigi-etal-2021-dataset}, and PaperQA2 and
OpenScholar answer questions with cited sources, evaluated on LitQA2 and
ScholarQABench \citep{skarlinski2024language,asai2026openscholar}. Missing a
few relevant papers costs little there. Set benchmarks instead ask for every
item that meets the conditions: RealScholarQuery and SPARBench for papers
\citep{he2025pasa,shi2025spar}, AutoResearchBench's Wide Research tasks
\citep{xiong2026autoresearchbench}, and QUEST for Wikipedia entities
\citep{malaviya-etal-2023-quest}. Like HALBench, they score sets with
precision, recall, or F1. HALBench also asks for numbers computed from the
set, such as counts and ratios. A nearly complete set can then still give a
wrong answer, so we score papers and numbers separately.

\paragraph{Fixed data versus a live service.}
Executable references are common over fixed data. DBLP-QuAD and SciQA
compute answers with queries over snapshots of scholarly knowledge graphs
\citep{banerjee2023dblpquad,auer2023sciqa}, Spider maps questions to SQL
\citep{yu-etal-2018-spider}, and Live API-Bench provides runnable database
APIs with verified answers \citep{elder-etal-2026-live}. Many HALBench
questions could also be one database query if HAL's records were a table;
the difficulty is reading the question and choosing the right fields and
conditions. Fixed data keeps answers stable, but agents never meet the
changes of a real service. FreshQA and LiveBench stay current by regularly
releasing new questions \citep{vu-etal-2024-freshllms,white2025livebench}, and
TemporalWiki studies models over successive snapshots of a changing source
\citep{jang-etal-2022-temporalwiki}. HALBench uses a live public service and
recomputes its answers with programs, so updating them needs no manual
annotation.

\paragraph{Evaluating agents and tool use.}
Surveys cover a wide range of agent and tool-use benchmarks
\citep{wang2024survey,qu2025tool,yehudai2025survey}. AgentBench, GAIA,
WebArena, and BrowseComp test interaction, reasoning, and web search
\citep{liu-etal-2024-agentbench,mialon2024gaia,zhou-etal-2024-webarena,wei2025browsecomp},
and API-Bank and ToolBench test calls to large API collections
\citep{li-etal-2023-api,qin2024toolllm}. Most report task success alone,
although \citet{kapoor2025ai} argue that agent evaluations should also
account for cost. HALBench sets a request limit on a public service and
reports request use. Most of these benchmarks are also in English, while
MAPS shows that language can affect agent performance
\citep{hofman-etal-2026-maps}.

\section{HALBench}
\label{sec:benchmark}

\begin{figure*}[t]
\centering
\includegraphics[width=\textwidth]{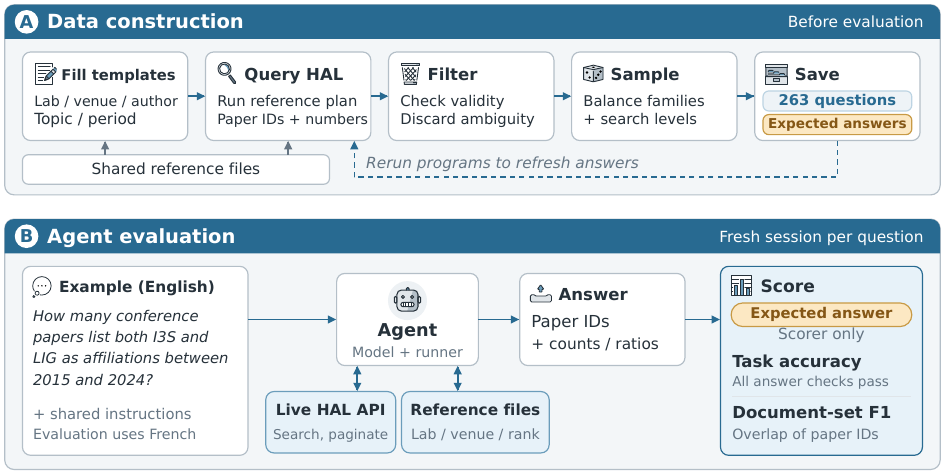}
\caption{HALBench construction (A) and evaluation (B). Reference programs
compute the expected answers through the live HAL API. Agents receive French
questions, shared instructions, and tools; only the scorer sees the expected
answers. The example is an English rendering of an evaluated French
question.}
\label{fig:workflow}
\end{figure*}

Figure~\ref{fig:workflow} shows how reference programs build questions and
answers, and how agents are evaluated on them.

\subsection{Task}

HAL is France's national open archive for published and unpublished
research. Its public search API\footnote{\url{https://api.archives-ouvertes.fr/search/}}
returns paper records with their authors, venues, years, and laboratory
identifiers \citep{hal-api-docs}. In HALBench, an agent answers each question
by calling tools: functions that search the API, look up laboratories and
venues in supplied reference files, and submit the answer; Appendix~\ref{sec:tools} lists these tools. Shared French
instructions define year ranges and how topic phrases are matched in titles or
keywords, as detailed in Appendices~\ref{sec:data-rules}
and~\ref{sec:evaluation-prompt}.

The agent decides which laboratories and venues to look up, which filters to
apply, and how to combine the results. It then submits the HAL identifiers of
the matching papers with any requested numbers.

\subsection{Dataset composition}
\label{sec:composition}

HALBench contains 263 French questions (Table~\ref{tab:composition}).
The 254 questions with matching papers cover three answer types, shown here
as shortened English translations:
\begin{itemize}
    \item \textbf{Paper lists:} ``How many conference papers list both I3S
    and LIG as affiliations between 2015 and 2024?'' The agent returns the
    identifier of every matching paper along with the count.
    \item \textbf{Count comparisons:} ``Did CEDRIC publish more at IWCMC in
    2020--2024 than in 2015--2019?'' The agent returns both counts, the period
    with more papers, and the papers of both periods.
    \item \textbf{Ratios:} ``What share of L3I's conference papers in
    2019--2023 appeared at venues ranked A or A*?'' The agent returns the
    numerator, the denominator, their ratio, and the numerator's papers.
\end{itemize}
Every question also has an English version, used in a smaller English
evaluation (Appendix~\ref{sec:english-eval}). Appendix~\ref{sec:examples}
gives French and English examples with their reference answers.

The remaining nine questions have no matching papers. Seven use invented venue names; two
pair real laboratories and venues that have no papers in the requested
period. They test whether an agent reports that nothing matches. They are
scored separately, so returning an empty list cannot raise the main scores;
Appendix~\ref{sec:no-match-results} reports their results.

\begin{table}[t]
\centering
\small
\renewcommand{\arraystretch}{1.15}
\begin{tabular}{@{}lr@{}}
\toprule
Question type & Questions \\
\midrule
Paper lists & 210 \\
Count comparisons & 24 \\
Ratios & 20 \\
\textbf{Main evaluation} & \textbf{254} \\
\midrule
No-match questions & 9 \\
\textbf{Total} & \textbf{263} \\
\bottomrule
\end{tabular}
\caption{Dataset composition. The nine no-match questions are scored
separately from the main 254 questions. Examples appear in
Appendix~\ref{sec:examples}.}
\label{tab:composition}
\end{table}

\subsection{Search levels and question families}
\label{sec:levels}

Each question's reference program follows a fixed search plan
(Section~\ref{sec:construction}). We group questions into three levels by
how the steps of that plan relate to each other.

\paragraph{L1: direct search.}
Every search uses only information in the question. For the I3S--LIG
example, the program filters on both laboratories and the year range, then
collects the matching papers.

\paragraph{L2: dependent search.}
A later search uses the result of an earlier one. For example, the program
finds the author with the most conference papers on ``speech recognition'' in
2020--2024, then collects all of that author's conference papers in the same
period, \emph{on any topic}. The author is not named in the question, and the
papers used to find the leader are only part of the answer.

\paragraph{L3: expanding search.}
A first search decides how many follow-up searches are needed. For example,
the program finds a laboratory's authors with at least two recent conference
papers on ``reinforcement learning'', then searches each author for earlier
papers and keeps those active in both periods.

Levels describe the reference program's plan; agents are free to search
differently. Appendix~\ref{sec:oracle-algorithm} walks through one program,
and Appendix~\ref{sec:examples} gives the full L2 and L3 questions.
The 19 question \emph{families} group questions that share a template and an
operation, such as comparing periods or finding the year with the most papers.
Each family belongs to a single level: 7 are L1 families, 6 are L2 families,
and 6 are L3 families, as Figure~\ref{fig:family-composition} in
Appendix~\ref{sec:family-size-results} shows.

\subsection{Building questions and reference answers}
\label{sec:construction}

\paragraph{Reference programs.}
Each family has a reference program. It takes the question's inputs
(laboratories, venues, topics, people, and periods), runs the family's
search plan against HAL, and computes the answer. For the L2 speech
recognition question, the program counts each author's topic papers in
2020--2024, keeps the leader (13 papers, two ahead of the runner-up), and
then collects all of that author's conference papers in the period: 49
papers. Each retrieved list is checked against the number of matches HAL
reports, so an incomplete list is never stored as a reference answer.

\paragraph{Checking the programs.}
We tested the programs in three ways during development. We deliberately
introduced known API mistakes, such as losing results between pages, and the
checks caught all of them. Fourteen control queries with known outcomes all passed.
A second route using different HAL fields recomputed 22 answers and found
every reference paper wherever its HAL fields allow
(Appendix~\ref{sec:validation-details}). The human review
in Section~\ref{sec:group-results} gives a further independent check.

\paragraph{Selection.}
A candidate question is kept only if its program completes and passes
construction checks: at least six reference papers, an L2 leader (author,
laboratory, or year) at least two papers ahead of the runner-up, comparison counts far enough apart that small record corrections
cannot flip the result, and a search plan within the request limit. We then
draw a fixed number of questions per L1, L2, or L3 family with a fixed random
seed, limiting reuse of laboratories, venues, topics, and people. Agent
results play no part in selection. The 263 questions are drawn from 1,077
generated candidates; related benchmarks have 50 to 400 questions
\citep{he2025pasa,skarlinski2024language,xiong2026autoresearchbench}.
Varying the inputs generates more questions without manual annotation, as
discussed in Appendix~\ref{sec:evaluation-coverage}.

\paragraph{Stored reference answers.}
For each question we store the expected paper identifiers and numbers.
Comparisons keep both paper sets and their counts; ratios keep the
numerator's papers and the denominator. Construction and evaluation share the
same laboratory identifiers, accepted venue names, and CORE2023 conference
rankings,\footnote{\url{https://portal.core.edu.au/conf-ranks/}} whose A*, A,
and B labels define the venue groups used in some questions.

Agents query live HAL but are scored against the stored reference answers.
To keep these answers stable, every search ignores papers deposited after
1 August 2026, a date fixed just before we began building the questions so
that all reference answers cover the same deposits; 
this cutoff is separate from the publication years asked
about. The cutoff keeps new papers out, but older records can still be
edited, for example when an author adds a laboratory affiliation. On a
smaller set of 43 questions, 1.5\% of the reference papers were edited within
two weeks of the cutoff. Rerunning a program gives the updated answer, and
Appendix~\ref{sec:reference-data-details} measures these edits.

\section{Evaluation}
\label{sec:evaluation}

\subsection{Agents and settings}
\label{sec:protocol}

We evaluate DeepSeek-V4-Flash-0731~\cite{deepseekai2026deepseekv4highlyefficientmilliontoken},
Gemma-4-31B-IT~\cite{gemmateam2026gemma4technicalreport},
GPT-5.6-Luna~\cite{gpt-5.6} (``Luna''),
Sonnet 5~\cite{claude-sonnet-5},
and Qwen3.8-27B~\cite{qwen38}.
DeepSeek, Gemma, and Qwen run in the lightweight agent program
\texttt{pi}\footnote{\url{https://pi.dev}}; Luna runs in \texttt{Codex} and
Sonnet in \texttt{Claude Code}, both at medium reasoning effort. All agents
receive the same 263 questions, French instructions, reference files, and
HALBench tools. Because the models run in different programs, we compare
complete agents (model plus program) rather than models alone;
Appendix~\ref{sec:harness-details} describes each setup.

Each question runs in a fresh session. The agent can query HAL and read the
reference files, but cannot see the reference answers or run shell commands.
Only answers submitted through \texttt{submit\_answer} are scored.

HAL is a public service, so using it sparingly is part of the task. Agents
may send at most 30 HAL requests for L1 and L2 questions and 50 for L3.
A tool call that collects paper identifiers fetches result pages
automatically, so one call can count as several requests. Tool responses
report the requests used and refuse searches beyond the limit; the agent can
still submit. Reading reference files and submitting are free. Each attempt
also stops after 45 model calls, 40 minutes, or 15 minutes of inactivity.
Questions that ended without a scored answer were retried; a submitted answer
was kept even when wrong, so each question has one final result.
Appendix~\ref{sec:missing-submissions} details these retries.

\subsection{Scores}
\label{sec:metrics}

Both scores use the 254 questions with matching papers; the nine no-match
questions are scored separately.

\paragraph{Task accuracy.}
Our main score is the percentage of questions answered correctly, judged by
comparing the final answer with the reference answer, as in GAIA
\citep{mialon2024gaia}. A paper list must contain every expected paper and
no extras. A comparison needs both counts and the winning side to be correct;
for period comparisons, the two counts may be given in either order, since
the answer format does not fix which period comes first. A ratio
needs the exact numerator papers and a value within 0.01 of the reference.
Appendix~\ref{sec:scoring-details}
gives the full scoring rules.

\paragraph{Document-set F1.}
This score measures overlap between the returned papers $P$ and the
reference papers $G$, penalizing both missing and extra papers, as QUEST does
for entity sets \citep{malaviya-etal-2023-quest}:
$$
    F_1(P,G)=\frac{2|P\cap G|}{|P|+|G|}
$$
For comparisons, $G$ combines both sides' papers; for ratios, it holds the
numerator's papers. F1 checks papers, not numbers: a comparison can have high
F1 and still fail task accuracy because a count is wrong. F1 is
averaged over all 254 questions on a 0--100 scale. Missing submissions count
as incorrect and receive zero F1.

\section{Results and Analysis}
\label{sec:results}

\subsection{Overall results}
\label{sec:overall-results}

\begin{table}[t]
\centering
\normalsize
\setlength{\tabcolsep}{4pt}
\renewcommand{\arraystretch}{1.18}
\begin{tabular}{@{}lrrrr@{}}
\toprule
 & \multicolumn{2}{c}{Scores} & \multicolumn{2}{c}{Answer failures} \\
\cmidrule(lr){2-3}\cmidrule(l){4-5}
Model & Acc. & F1 & Wrong & Missing \\
\midrule
\rowcolor{resultgroup}
\multicolumn{5}{@{}l}{\textbf{\textit{Closed weights}}} \\[2pt]
Luna med. & \textbf{60.6} & \textbf{85.4} & 100 & 0 \\
Sonnet med. & 50.4 & 80.7 & 126 & 0 \\
\rowcolor{resultgroup}
\multicolumn{5}{@{}l}{\textbf{\textit{Open weights}}} \\[2pt]
DeepSeek & \textbf{57.5} & \textbf{81.2} & 96 & 12 \\
Gemma & 50.8 & 73.4 & 114 & 11 \\
Qwen-3.8 & 55.5 & 76.1 & 98 & 15 \\
\bottomrule
\end{tabular}
\caption{Final results on the 254 questions with matching papers. Acc. and F1
use a \mbox{0--100} scale; accuracy has a 95\% Wilson margin of about
$\pm6$ points. Wrong counts incorrect submitted answers; Missing counts
questions without a submission. Bold marks the best score within each group.
Luna is GPT-5.6-Luna and Sonnet is Sonnet~5, both at medium effort.}
\label{tab:system-results}
\end{table}

\begin{table*}[t]
\centering
\small
\renewcommand{\arraystretch}{1.18}
\begin{tabular*}{\linewidth}{@{\extracolsep{\fill}}l*{12}{r}@{}}
\toprule
 & \multicolumn{6}{c}{\textbf{By answer type}} & \multicolumn{6}{c}{\textbf{By search level}} \\
\cmidrule(lr){2-7}\cmidrule(l){8-13}
Model & \multicolumn{2}{c}{\shortstack{Paper lists\\$n=210$}} & \multicolumn{2}{c}{\shortstack{Comparisons\\$n=24$}} & \multicolumn{2}{c}{\shortstack{Ratios\\$n=20$}} & \multicolumn{2}{c}{\shortstack{L1\\$n=74$}} & \multicolumn{2}{c}{\shortstack{L2\\$n=90$}} & \multicolumn{2}{c}{\shortstack{L3\\$n=90$}} \\
\cmidrule(lr){2-3}\cmidrule(lr){4-5}\cmidrule(lr){6-7}\cmidrule(lr){8-9}\cmidrule(lr){10-11}\cmidrule(lr){12-13}
 & Acc. & F1 & Acc. & F1 & Acc. & F1 & Acc. & F1 & Acc. & F1 & Acc. & F1 \\
\midrule
\rowcolor{resultgroup}
\multicolumn{13}{@{}l}{\textbf{\textit{Closed weights}}} \\[2pt]
Luna med. & \textbf{70.5} & \textbf{90.5} & 25.0 & \underline{64.6} & 0.0 & \underline{57.4} & 37.8 & \underline{75.4} & \underline{84.4} & 89.9 & \textbf{55.6} & \textbf{89.2} \\
Sonnet med. & 56.2 & 82.9 & \underline{29.2} & \textbf{75.8} & \textbf{15.0} & \textbf{62.5} & \textbf{45.9} & \textbf{81.6} & 82.2 & \underline{90.6} & 22.2 & 69.9 \\
\rowcolor{resultgroup}
\multicolumn{13}{@{}l}{\textbf{\textit{Open weights}}} \\[2pt]
DeepSeek & \underline{65.7} & \underline{88.5} & \underline{29.2} & 59.5 & \underline{5.0} & 30.8 & 40.5 & 66.9 & \textbf{88.9} & \textbf{94.6} & \underline{40.0} & \underline{79.6} \\
Gemma & 57.6 & 80.5 & \textbf{33.3} & 56.1 & 0.0 & 19.0 & 40.5 & 61.6 & 82.2 & 88.8 & 27.8 & 67.7 \\
Qwen-3.8 & 64.3 & 84.6 & 20.8 & 51.0 & \underline{5.0} & 17.6 & \underline{41.9} & 59.9 & \underline{84.4} & 90.0 & 37.8 & 75.5 \\
\bottomrule
\end{tabular*}
\caption{Accuracy (Acc., \%) and mean F1 (0--100) by answer type and
search level. Both groupings cover the same 254 questions; all comparisons
and ratios are at L1. Missing submissions score zero. Bold marks the best
score per column and underlining the second best. Accuracy intervals are in
Appendix~\ref{sec:result-uncertainty}.}
\label{tab:task-groups}
\end{table*}

The five agents answer between 50.4\% and 60.6\% of the questions correctly,
as shown in Table~\ref{tab:system-results}. 
Accuracy differs more across question types than across agents: paired
tests find only two significant differences, with Luna ahead of Sonnet and
Gemma, as detailed in Appendix~\ref{sec:result-uncertainty}. We therefore
focus on what makes questions hard for all agents.

\begin{figure}[!htb]
\centering
\includegraphics[width=\linewidth]{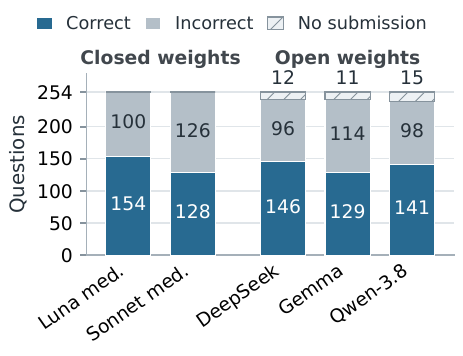}
\caption{Final outcomes on the 254 questions with matching papers. Wrong
answers and missing submissions both count as incorrect.}
\label{fig:outcomes}
\end{figure}

Figure~\ref{fig:outcomes} splits each agent's questions into correct, wrong,
and missing answers. Wrong answers are far more common than missing ones.
Only the open-weight agents leave questions unanswered: DeepSeek and Gemma
mostly run out of turns, and 13 of Qwen's 15 missing answers are timeouts. 
Appendix~\ref{sec:missing-submissions} provides more details. 
On the nine no-match questions, every agent
answers eight or nine correctly; the full details are
in Appendix~\ref{sec:no-match-results}.

\begin{table}[t]
\centering
\small
\setlength{\tabcolsep}{7pt}
\renewcommand{\arraystretch}{1.15}
\begin{tabular}{@{}lrrr@{}}
\toprule
Model & \shortstack{L1\\$n=74$} & \shortstack{L2\\$n=90$} & \shortstack{L3\\$n=90$} \\
\midrule
\rowcolor{resultgroup}
\multicolumn{4}{@{}l}{\textbf{\textit{Closed weights}}} \\[2pt]
Luna med. & 12.5 & 8.1 & 11.3 \\
Sonnet med. & 16.6 & 8.3 & 16.5 \\
\rowcolor{resultgroup}
\multicolumn{4}{@{}l}{\textbf{\textit{Open weights}}} \\[2pt]
DeepSeek & 19.2 & 12.1 & 22.2 \\
Gemma & 17.4 & 11.6 & 21.1 \\
Qwen-3.8 & 23.1 & 15.5 & 24.6 \\
\midrule
Request limit & 30 & 30 & 50 \\
\bottomrule
\end{tabular}
\caption{Mean HAL requests per question by search level, over all outcomes
of the final attempts. The last row gives the request limits.}
\label{tab:requests-by-level}
\end{table}

\paragraph{Request use.}
Table~\ref{tab:requests-by-level} shows the average number of HAL requests 
sent by each agent per question, from 10.5 to 20.9. 
More requests do not increase accuracy: Luna
is both the most accurate agent and the most frugal, while Qwen sends the
most requests and ranks third. Every agent uses the fewest requests at L2,
the level it also answers best. 
Across the five agents, 140 question attempts reach the request limit. 
Reaching the limit does not prevent agents from submitting an answer;
Appendix~\ref{sec:request-accounting} gives more details.

\subsection{What makes questions hard}
\label{sec:group-results}

Table~\ref{tab:task-groups} splits the questions by answer type and by
search level. Differences between question groups are much larger than
differences between agents, and every agent shows the same three patterns.

\paragraph{Exact counts.}
Agents answer 56.2\% to 70.5\% of paper lists correctly, but at most 33.3\% of
comparisons and 15\% of ratios. These need exact counts, so finding most of
the papers is not enough, and their F1 stays well above their accuracy.
Period comparisons show this clearly: agents name the period with more papers
on 11 or 12 of the 12 questions, but give both counts correctly on only 5 to 8, as
Appendix~\ref{sec:wrong-numbers} illustrates.

\paragraph{Expanding searches.}
All agents score highest at L2 (82.2\% to 88.9\%); overall L1 scores are lower
because all comparisons and ratios are at L1. On paper lists alone, agents
answer 73--83\% at L1 and 82--89\% at L2, but only 22--56\% at L3. A single
dependent search is usually handled well; running one search per author or
group member is where agents lose papers. A smaller English evaluation with
DeepSeek and Qwen, reported in Appendix~\ref{sec:english-eval}, also finds
L3 much harder than L2.

\paragraph{Large collections.}
Accuracy stays between 49\% and 67\% up to 50 expected papers, falls to
45--55\% between 51 and 150, and drops to zero above 150. 
Appendix~\ref{sec:family-size-results} gives results for all 19 L1, L2, and L3 families.
No agent answers any of the ten questions
that require more than 150 papers, or any of the 12 laboratory comparisons. These questions cover a laboratory's
papers at all conferences of a given rank, so the agent must collect a large
share of its output within the request limit; agents reach the limit on 2 to
11 of the laboratory comparisons. By contrast, every agent answers all 12
questions about papers that list two laboratories.

\paragraph{Human review.}
To check that the hard questions can be answered, a human reviewer attempted
12 questions, four per level, with the same instructions and reference files
and no other assistance. Eleven were judged feasible; the twelfth attempt
missed a venue restriction. 
The feasible questions include a 612-paper laboratory
comparison that every agent missed, which the reviewer answered with one
download of each laboratory's papers, filtered locally.
The reviewer's misses resemble the agents' errors. For a leading-author
question, the reviewer kept only the five papers that identified the author,
instead of the author's full set of 47 papers; two other answers contained
every reference paper plus a few extras.
Full details of the procedure and results are in 
Appendix~\ref{sec:human-feasibility}.

\begin{table}[!t]
\centering
\small
\setlength{\tabcolsep}{3pt}
\renewcommand{\arraystretch}{1.18}
\begin{tabular}{@{}lrrrrr@{}}
\toprule
& \multicolumn{2}{c}{Incorrect answers} & \multicolumn{3}{c}{Paper-list errors} \\
\cmidrule(lr){2-3}\cmidrule(l){4-6}
Model & $n$ & F1 & \shortstack{Missing\\only} & \shortstack{Extra\\only} & Both \\
\midrule
\rowcolor{resultgroup}
\multicolumn{6}{@{}l}{\textbf{\textit{Closed weights}}} \\[2pt]
Luna med. & 100 & 63.0 & 16 & 29 & 17 \\
Sonnet med. & 126 & 61.0 & 20 & 35 & 37 \\
\rowcolor{resultgroup}
\multicolumn{6}{@{}l}{\textbf{\textit{Open weights}}} \\[2pt]
DeepSeek & 96 & 63.1 & 16 & 27 & 28 \\
Gemma & 114 & 50.4 & 28 & 20 & 37 \\
Qwen-3.8 & 98 & 53.4 & 13 & 32 & 27 \\
\bottomrule
\end{tabular}
\caption{Incorrect submitted answers ($n$ per agent) and their mean F1. The
last three columns cover wrong paper lists only, classified by missing
papers, extra papers, or both.}
\label{tab:error-types}
\end{table}

\subsection{Wrong answers usually contain extra papers}
\label{sec:errors}

Table~\ref{tab:error-types} breaks down the incorrect submissions. For every
agent, 67--82\% of wrong paper lists contain papers that should not be there,
sometimes alongside missing ones. Wrong answers still overlap heavily with
the reference papers, and near-complete paper lists can come with wrong
numbers: as Appendix~\ref{sec:wrong-numbers} shows,
Qwen's answer to LIP6's IJCAI comparison has only one extra paper
(F1 97.7), but both of its counts are wrong.

\begin{table}[t]
\centering
\small
\setlength{\tabcolsep}{5pt}
\begin{tabular}{@{}lrrrr@{}}
\toprule
Check results & L1 & L2 & L3 & All \\
\midrule
Venue or rank & 863 & 0 & 0 & 863 \\
Document type & 2 & 37 & 434 & 473 \\
Publication period & 0 & 2 & 93 & 95 \\
Laboratory & 32 & 0 & 0 & 32 \\
Deposit cutoff & 10 & 4 & 11 & 25 \\
Passes listed checks & 6 & 530 & 2,037 & 2,573 \\
Not found or malformed ID & 0 & 4 & 8 & 12 \\
\midrule
Total & 913 & 577 & 2,583 & 4,073 \\
\bottomrule
\end{tabular}
\caption{Extra papers in incorrect answers by search level and by the first
question condition they fail, pooled over the five agents. Laboratory and
venue are checked only at L1.}
\label{tab:extra-papers}
\end{table}

\paragraph{Where extra papers come from.}
To understand why agents add these papers, we checked each of the 4,073
extra papers against its question's conditions using its HAL record;
Table~\ref{tab:extra-papers} summarizes the results. At L1, the cause is
clear: 95\% of extra papers come from a venue or rank the question does not
ask for. At L2 and L3, by contrast, most extra papers pass these checks.
Testing the remaining conditions of each question family, as detailed in
Appendix~\ref{sec:extra-audit}, shows that they instead come from a wrong
intermediate selection: a laboratory other than the leading one at L2, and
authors the question does not target at L3. In other words, agents often
find the right candidates but then fail to apply the final test.

\paragraph{Inspected searches.}
The recorded searches show both kinds of selection error: dropping a
condition adds papers, while narrowing one loses them. For anomaly-detection
authors active in two periods, Sonnet drops the conference-paper filter when
checking the earlier period, so seven authors pass instead of three and its
list has 28 papers instead of 15. Conversely, for SAMOVAR's share of papers
at A/A* conferences, Luna restricts the venues to artificial intelligence and
machine learning, so its numerator has only 25 papers instead of 91.
Appendix~\ref{sec:failure-examples} describes these and further cases.

\section{Discussion}
\label{sec:discussion}

\paragraph{Errors come mostly from search conditions.}
HALBench's two scores show that agents often find most of the right papers
yet still give the wrong answer. The hard numerical questions do not involve
hard calculations; their counts depend on collecting the right papers under
every condition in the question.
Most wrong lists contain extra papers. At L1 these come from venue names
matched too loosely; at L2 and L3 they come from choosing the wrong laboratory, year or
authors at an intermediate step. This suggests simple
safeguards for agent builders: check each condition of the question against
the final search, compare collected lists with the totals the API reports,
and plan large collections so that they fit the request limit.

\paragraph{Using a public service sparingly.}
Request limits make efficiency part of the task. Among our agents,
efficiency does not cost accuracy: the most accurate agent also sends the
fewest requests. Questions over a laboratory's whole output show
where planning matters most. The human reviewer answered a 612-paper
comparison with one download per laboratory, while agents spent their budget on narrow searches. Reporting request
use next to accuracy, as recommended for agent evaluation in general
\citep{kapoor2025ai}, makes this trade-off visible.

\paragraph{Keeping the benchmark current and extending it.}
Because every answer comes from a program, HALBench can follow HAL as it
changes: rerunning the programs updates the answers under the same rules,
and the same programs can generate larger question sets. The approach needs
only structured metadata and a search API, so it could be adapted to other
open scholarly indexes such as OpenAlex \citep{priem2022openalex}; services
with less curated affiliations would need more checks on their answers.

\section{Conclusion}
\label{sec:conclusion}

HALBench evaluates agents on French questions answered through HAL's live
scholarly API. Reference programs compute every answer, so answers can be
checked, recomputed as records change, and generated for new questions.
Five agents answer at most 60.6\% of the questions with matching papers.
They handle a single dependent search well but struggle with exact counts,
expanding searches, and large collections. Most of their wrong lists contain
extra papers, which come from venue names matched too loosely or from
wrongly selected authors and laboratories. A human review confirms that questions every agent missed can be
answered.

\newpage
\section*{Limitations}

\paragraph{Evaluation scope.}
Each agent was evaluated once, with one French prompt and shared request,
turn, and time limits. Repeated runs would show how much scores vary. English was evaluated only on a smaller set, reported in
Appendix~\ref{sec:english-eval}, because HALBench is most likely to be used
by French-speaking users of HAL. The tools also cap
how many records one call returns, and they handle pagination, so the results
do not measure use of the raw API.

\paragraph{Question set.}
The questions come from templates rather than real user requests, so the
results may not transfer to such requests. The human review covers 12
selected questions; it shows that questions are feasible rather than
measuring human accuracy. It does show that some questions every agent
missed can be answered with the same tools and instructions.

\paragraph{Reference answers.}
Answers are computed from HAL's metadata. Authors are matched by their
recorded names, topics by exact phrases, and venues through a list of
conference titles. Errors in HAL
records or in these mappings can carry into the reference answers, and
label errors are known to affect benchmark results
\citep{gema-etal-2025-done}.

\paragraph{A changing archive.}
Agents search live HAL, but scores use answers stored when the questions were
built. HAL records keep being edited after the cutoff: on a smaller set,
1.5\% of the reference papers were edited within two weeks
(Appendix~\ref{sec:reference-data-details}). An agent may therefore see
slightly different records than its stored answer assumes. We have not yet
tracked scores across archive dates; rerunning the reference programs makes
this possible.

\section*{Ethical Considerations}

HALBench queries the public HAL API, whose metadata HAL distributes under the
CC0 license.\footnote{\url{https://doc.hal.science/en/aspects-juridiques/conditions-de-reutilisation/}}
We release the HALBench questions and reference answers under the CC BY 4.0
license and the code under the MIT license. Although the metadata is public,
aggregation by author or
institution can still affect people. HALBench's outputs should not be treated as
stand-alone evidence for hiring, promotion, funding, or comparisons of research
quality. Paper counts and venue rankings omit differences among fields
and career stages.

Figure~\ref{fig:workflow} uses icons from
OpenMoji\footnote{\url{https://openmoji.org}} under the CC BY-SA 4.0 license;
the figure is shared under the same license.

\paragraph{Use of AI assistants.}
We used LLMs to assist with writing, mainly in the appendices, and for
grammar and spelling checks. All ideas and analyses in this paper are the
authors' own, and the authors are responsible for its content.

\bibliography{custom}

\clearpage
\appendix

\section{Tools and Their Use}
\label{sec:tools}

A tool is a function that the agent calls by choosing its name and supplying
inputs. The benchmark runs the function and returns a structured result,
such as document records, identifiers, counts, or an error message. The agent
uses this result to choose its next action. Table~\ref{tab:tools} lists the
eight tools available in the reported evaluation, where reference access is
enabled. Tool names and descriptions are in English. The companion material
provides their full descriptions and input definitions, including the
field-matching guidance shown to agents.

\begin{table*}[t]
\centering
\small
\setlength{\tabcolsep}{3pt}
\begin{tabular}{@{}p{0.35\textwidth}p{0.61\textwidth}@{}}
\toprule
Tool & Purpose \\
\midrule
\texttt{hal\_search} & Search records, obtain counts, or list field values and their counts. \\
\texttt{hal\_enumerate\_docids} & Collect document identifiers matching the supplied filters. \\
\texttt{hal\_ref\_structure} & Search HAL's live registry of research organizations. \\
\texttt{refs\_structure\_lookup} & Look up laboratory identifiers and locations in the supplied registry. \\
\texttt{refs\_core\_rank} & Look up a venue's CORE2023 rank. \\
\texttt{refs\_list\_venues} & List CORE venues, optionally filtered by rank or research field. \\
\texttt{refs\_venue\_forms} & List the accepted HAL conference-title strings for a venue or rank. \\
\texttt{submit\_answer} & Submit document identifiers and requested numbers. \\
\bottomrule
\end{tabular}
\caption{Tools available to agents. The three \texttt{hal\_} tools
query HAL. The four \texttt{refs\_} tools read supplied reference data.
\texttt{submit\_answer} records the final answer.}
\label{tab:tools}
\end{table*}

\paragraph{Searching and collecting results.}
For \texttt{hal\_search}, the agent supplies a query (\texttt{q}) and can add
filters (\texttt{fq}), requested fields (\texttt{fl}), a result count
(\texttt{rows}), and a sort order. Setting \texttt{rows=0} requests a count
without document records. The optional \texttt{facet\_field} returns values
of a field and their counts, for example publication years or author names.
The agent can then pass filters to \texttt{hal\_enumerate\_docids} to collect
document identifiers. This tool collects results page by page and checks
the resulting set against HAL's reported total.

Tool responses have size limits. A search returns at most 25 document
records or 60 field values with their counts; large record fields can also be shortened or
omitted, with this reported in the output. An identifier call refuses queries
matching more than 2,000 documents and returns at most 500 identifiers, with
a \texttt{truncated} flag if the list is incomplete. The agent must narrow or
split such queries and combine the resulting sets. The live structure lookup
returns at most 25 entries. Thus, automatic pagination does not remove the
agent's responsibility to check that it has all required results.

\paragraph{Using reference data.}
The local lookups provide laboratory identifiers, locations, venue rankings,
and accepted venue-name variants. They do not return paper sets or expected
answers. For example, \texttt{refs\_venue\_forms} takes a venue name or CORE
rank and returns up to 50 name variants per page. The agent requests further
pages until \texttt{has\_more} is false, builds its own conference-title
filters, and searches HAL with them. Long filters may need several requests.
Appendix~\ref{sec:data-rules} describes the supplied reference data.

\paragraph{A typical sequence.}
For a question about a laboratory's papers at a named conference, the agent
can first look up the laboratory's identifiers and the conference's accepted
names. It then builds filters for those identifiers and names, the publication
period, document type, and deposit-date cutoff. It retrieves the matching
identifiers, combines any separate result sets without duplicates, computes
the requested numbers, and calls \texttt{submit\_answer}. This is an example
of tool use, not a fixed sequence imposed on the agent.

\paragraph{Submitting and counting requests.}
\texttt{submit\_answer} requires a \texttt{docids} list. Additional fields
depend on the question: \texttt{count}; \texttt{numerator},
\texttt{denominator}, and \texttt{ratio}; or \texttt{n\_a}, \texttt{n\_b},
and \texttt{winner}. When no papers match, the agent submits an empty list and
count zero.
Only this structured submission is scored, using the rules in
Section~\ref{sec:metrics}. Local reference lookups and submission use no HAL request
budget. A HAL tool can send several network requests, so one tool call need
not cost one request. Responses include cumulative request use; calls that
would exceed the remaining budget are refused. Appendix~\ref{sec:request-accounting}
documents the recorded request-counter discrepancies.

\section{Building the Benchmark}
\label{sec:data-rules}

This appendix describes how the reference programs compute answers, how they
were checked, how the evaluated questions were selected, and the reference
data and matching rules they rely on.

\subsection{Reference programs}
\label{sec:oracle-algorithm}

Each of the 19 question families has its own reference program.
Given the question inputs (laboratories, venues, topics, people, and
periods), it queries HAL, computes the answer, and checks that the result
makes a sound question. If any check fails, the inputs are discarded. The
evaluated questions were all built with live HAL requests on 11--12
September 2026.

\paragraph{A worked example.}
The L2 question in Section~\ref{sec:levels} asks for all conference papers,
on any topic, by the most prolific author on ``speech recognition'' in
2020--2024. Its reference program runs as follows:
\begin{enumerate}
  \item Count each author's conference papers on ``speech recognition'' in
  2020--2024.
  \item Take the leading author, Yannick Est\`eve (13 papers). Discard the
  question if the leader is fewer than two papers ahead; here the runner-up has 11.
  \item Retrieve all of this author's conference papers in 2020--2024, with
  the topic filter removed.
  \item Discard the question if fewer than six papers are found.
  \item Store the 49 paper identifiers, their count, and the intermediate
  results: the author and the two leading counts.
\end{enumerate}
\paragraph{Why the second search has a different scope.}
The first search is restricted to a topic so that its author counts identify
the leader. The requested answer is broader: all of that author's conference
papers in the period, including papers on other topics. Counting each
author's topic papers therefore identifies the leader but does not provide
the full paper list.
The reference program uses the discovered name in a second search with the
topic restriction removed. This describes the reference plan; agents may
combine these operations or use another route to the answer.

The other families follow the same pattern with different steps. At L1, all
searches use the question inputs directly; at L3, the program runs one
follow-up search for each item of an earlier result, such as each author in
a group.

\paragraph{How papers are retrieved.}
Every request includes the deposit-date cutoff of
Appendix~\ref{sec:reference-data-details}. Results are collected page by page,
and the total is compared with the number of matches HAL reports; if the two
differ, construction stops instead of storing an incomplete list. A
laboratory is matched through all of its HAL identifiers, a venue through its
list of exact conference titles, and a topic through the exact phrase in
titles or keywords. Long title lists are split over several requests and the
results merged.

\paragraph{Construction checks.}
A candidate question is kept only if:
\begin{itemize}
  \item it has at least six reference papers (except the no-match controls);
  \item in L2 families, the entity found first (an author, laboratory,
  advisor, or year) leads the runner-up by at least two papers;
  \item in comparisons, both sides are non-empty and differ by at least five
  papers and 15\% of the larger count, so small record corrections cannot
  reverse the answer;
  \item in ratios, the numerator has at least ten papers;
  \item in L3 families, the group searched one by one has a bounded size
  (for example, 4 to 20 authors);
  \item its reference program stays within the level's request limit (30 at L1 and L2,
  50 at L3).
\end{itemize}
The program's cost counts one per search, whereas agents' requests also
include each additional page of results. The costliest evaluated programs need
13, 3, and 37 searches at L1, L2, and L3.

\paragraph{Tied leading authors.}
In six of the 23 questions of the L3 family about authors with no topic
papers coauthored with the leading author, several authors share the highest
count in the requested period, and the program takes the first author HAL
returns. Since these questions do not specify a tie-break,
Appendix~\ref{sec:result-uncertainty} also reports results with all six
omitted.

\paragraph{Laboratory acronyms.}
In 22 L2 and L3 questions, a laboratory is named by an acronym that other
laboratories in France also use. L1 questions additionally give the city.
The shared instructions define eligible laboratories through the supplied
48-entry registry, where each acronym identifies one laboratory. Agents
therefore need to look up the named laboratory in this registry.

\paragraph{Levels and selection.}
A question's level follows from its reference program's steps: L3 if one step repeats a
search for each item of an earlier result, L2 if a step uses an earlier
result, and L1 otherwise. Questions are then drawn from the kept candidates
to fill fixed quotas per L1, L2, or L3 family, using a seeded random order and
limits on reused laboratories, venues, topics, and people
(Appendix~\ref{sec:evaluation-coverage}). Agent results play no part.

\paragraph{No-match controls.}
The nine no-match questions are built separately, three per level. At L1,
one pairs a laboratory with an invented venue and two pair a laboratory with
a real venue where it has no papers in the requested period; all three are
queried and kept only if the result is empty. At L2 and L3, each control
takes an existing question and restricts its final search to an invented
venue, so the answer is empty by construction.

\subsection{Checks on the reference programs}
\label{sec:validation-details}

\paragraph{Injected mistakes.}
We reintroduced mistakes found while building the programs and checked
whether the pipeline catches them. Offset-based paging loses up to a third
of the results on large queries; the comparison with HAL's reported total
stops construction, and a second route disagrees when that check is turned
off. A ratio denominator widened to journal articles, and a facet check based
on row counts instead of totals, were also detected. A long query sent as a
form request, which HAL silently truncates, could not be triggered by the
tested question, since both routes returned the correct six papers.

\paragraph{Control queries.}
Fourteen queries with known outcomes all passed. Nine must return nothing,
such as contradictory filters or impossible laboratory--venue pairs; five
add one filter at a time, and each step must shrink the result.

\paragraph{Second route.}
For 22 questions, we recomputed the answer with different HAL fields:
laboratory acronyms instead of identifiers, and word-level title search
instead of exact conference titles. This route found every reference paper
in 18 questions. The four exceptions all involve LIP6, whose current HAL
record carries its acronym only in its name, so the acronym field misses it.
Papers found only by the second route are expected, because word-level search
also matches workshops and co-located events that the questions exclude.

\FloatBarrier

\subsection{Evaluation coverage and selection}
\label{sec:evaluation-coverage}

\paragraph{Scoring coverage.}
The automatically generated question set contains 270 questions with matching papers and
nine with no matching papers. The reported evaluation includes 254 of the
former and all nine of the latter. The remaining 16 questions, all at L1, request
ordered rankings: eight ask for top authors and eight for top laboratories.
Their reference answers exist, but the submission format and scorer do not
support ordered lists. These questions are excluded from all reported results.

\paragraph{Distribution across retrieval levels.}
Of the 254 questions with matching papers, L1 contains 30 paper-list questions,
24 comparisons, and 20 ratios. L2 and L3 each contain 90 paper-list questions.
There are also three questions with no matching papers at each level.
Answer type and retrieval level therefore describe different aspects of a
question: what to return and how the reference program finds it.

\paragraph{Selection.}
Questions are selected using a fixed seed, recorded with the construction
results. Within each family and level, selection allows at most two questions using
the same entities and operation with different periods. It also limits
repeated question inputs to three uses of a topic, two of a laboratory,
three of a venue, and one of a named person. Candidates must pass the
reference-program checks before selection. Minimum answer sizes in those
checks therefore affect the final collection, even though model scores play
no part in selection.

\paragraph{Size of the initial evaluation.}
The 263-question set provides an initial evaluation across 19 families.
Its size follows from the preset family and level quotas and the scoring
coverage described above. Several related scholarly agent benchmarks also
use compact question sets: RealScholarQuery and SPARBench each contain
50 queries~\cite{he2025pasa,shi2025spar}, and LitQA2 contains 248
questions~\cite{skarlinski2024language}. Larger collections also exist:
AutoResearchBench contains 1,000 questions, including 400 in its
WideResearch task~\cite{xiong2026autoresearchbench}. Moreover, a generated
collection can be larger than the subset evaluated in a paper: SciQA
contains 100 handcrafted and 2,465 generated questions, while its original
experiments use the 100 handcrafted questions~\cite{auer2023sciqa}.

\paragraph{Extending the question pool.}
During construction, the generator produced an initial pool of 1,077
candidates with automatically computed reference answers, before request-budget
and final sampling checks.
This larger pool has not yet been evaluated in full by agents; all reported
results use the selected 263 questions. The templates and reference programs
can generate further questions by varying laboratories, venues, topics,
people, or publication periods, without manual annotation. Larger
evaluations would keep the same validity, request-budget, and diversity
checks.

\subsection{Reference data and matching rules}
\label{sec:reference-data-details}

\paragraph{Deposit-date cutoff.}
The evaluated question set was built using live HAL requests and records a cutoff of
\textbf{1 August 2026 at 00:00 UTC}. The \emph{deposit date} determines whether
a record is within this boundary; the \emph{publication year} determines
whether it is within the period asked about. All requests apply the deposit
cutoff independently of the requested publication period. Publication periods
include five- and ten-year windows and adjacent five-year comparisons.
Questions involving 2026 cover a partial year under the stated cutoff.

\paragraph{Records keep changing.}
The cutoff fixes which papers \emph{can} enter an answer: anything deposited
later is ignored. It does not freeze the records themselves. Authors and
librarians keep editing older records, for example to add an affiliation,
correct a conference title, or change the document type. When the edited
field is one a question filters on, the paper can enter or leave that
question's answer.

We measured these edits 13 days after the cutoff, on a set of 43 questions
built with the same reference programs:
\begin{itemize}
  \item 3.7\% of all records deposited before the cutoff (173,230 of 4.63
  million) had been edited since, and 851 more were edited the next day.
  \item 55 of the 3,608 reference papers (1.5\%) had been edited, in 16 of
  the 43 questions.
\end{itemize}
Not every edit touches a field that a question uses, so these numbers are an
upper bound on how many answers actually changed. The scores in this paper
use the stored answers, which record exactly what each agent was compared
against. Rerunning the programs gives the answers for the current state of
HAL.

\paragraph{Time periods.}
Single-window candidates use 2015--2024, 2015--2019, 2016--2020,
2017--2021, 2019--2023, 2020--2024, 2021--2025, 2022--2026, and 2016--2025.
Cross-period questions use 2015--2019 versus 2020--2024, 2016--2020 versus
2021--2025, or 2017--2021 versus 2022--2026. Some ranking questions use single
years.

\paragraph{Topic and author matching.}
A quoted topic must appear as that exact phrase in a paper's title or keywords;
synonyms and translations do not count. Author searches use the names stored
in HAL. Different spellings of a name are kept separate. Papers by different
people with the same name are grouped together. The shared prompt specifies
this matching rule; it does not supply a list of author names. When a
question asks for a leading author, that name must be discovered from HAL.

\paragraph{Reference files and matching.}
The laboratory reference covers 48 research units in 12 French regions.
The question set also uses CORE2023 and a supplied venue-name mapping. These reference files define which
laboratories and venues the task includes and are available to the agent.
For leading-laboratory questions, the reference program searches within
the 48-unit registry; Appendix~\ref{sec:human-feasibility} illustrates this scope.
The shared prompt specifies which conference tracks count,
excludes records representing whole institutions from laboratory rankings, and limits
thesis supervision to people recorded in the thesis-director field. The exact
prompt and reference files are needed to reproduce the same evaluation
conditions.

\section{Evaluation Setup}
\label{sec:harness-details}

This appendix gives the scoring rules, agent settings, stopping and retry
rules, and request accounting used in the evaluation.

\subsection{Evaluation scope and scoring}
\label{sec:scoring-details}

\paragraph{Scored sample.}
The main results use all 254 supported questions with matching papers and
report the nine questions without matches separately. For the nine questions with no matches, the 95\% Wilson intervals are
70.1--100\% for 9/9 and 56.5--98.0\% for 8/9.

\paragraph{Task accuracy.}
Each answer is checked against its stored reference:
\begin{itemize}
  \item For paper lists, the returned identifiers must match the reference
  set exactly. A separately reported count is not checked.
  \item For comparisons, both counts and the winning group must be correct.
  An exact paper list is not required for task accuracy.
  \item For ratios, the numerator's paper list must be exact and the ratio
  must be within 0.01 of the reference value.
\end{itemize}
Intermediate choices, such as an author or year used to plan a later search,
are not scored separately.

\paragraph{Count order in period comparisons.}
Period questions name the later period first (``more in 2020--2024 than in
2015--2019?''), while the reference stores the earlier period first.
The answer format asks for a ``first'' and ``second'' count without resolving
this difference. We therefore accept either count order when the agent
correctly names the winning period. A side letter alone does not justify
reversing the counts. The benchmark scorer and paper analysis use the same
rule. Laboratory comparisons use
the same order in the question and reference, so they are unaffected.

\paragraph{Paper sets used for F1.}
F1 compares returned and reference identifiers after removing duplicates.
For comparisons, the reference set combines both groups' papers; for ratios,
it contains only the numerator's papers. Empty paper lists and missing
submissions receive zero F1 on questions with matching papers. Both main
scores include all 254 such questions, including incorrect answers and
missing submissions. The nine questions without matches are reported
separately as the number answered correctly out of nine.

\subsection{Agent settings and tool access}
\label{sec:agent-setup-details}

\begin{table*}[t]
\centering
\small
\setlength{\tabcolsep}{2.5pt}
\begin{tabular*}{\textwidth}{@{\extracolsep{\fill}}lp{0.21\textwidth}p{0.23\textwidth}p{0.25\textwidth}@{}}
\toprule
Model & Agent program & Generation settings & Access \\
\midrule
\rowcolor{resultgroup}
\multicolumn{4}{@{}l}{\textbf{\textit{Closed weights}}} \\[2pt]
Luna med. & Codex 0.154.0 & medium effort & ChatGPT subscription \\
Sonnet med. & Claude 2.1.283 & medium effort & Claude subscription \\
\rowcolor{resultgroup}
\multicolumn{4}{@{}l}{\textbf{\textit{Open weights}}} \\[2pt]
DeepSeek & pi 0.85.1 & \shortstack[l]{$T=1.0$\\$p=.95$} & Albert \\
Gemma & pi 0.85.1 & \shortstack[l]{$T=1.0$\\$p=.95$} & Albert \\
Qwen-3.8 & pi 0.85.1 & \shortstack[l]{$T=.7$\\$p=.8$} & \shortstack[l]{local\\UD-Q4\_K\_M} \\
\midrule
\multicolumn{4}{@{}l}{\textbf{\textit{Additional agents}}} \\[2pt]
Mistral-3.2 & pi 0.85.1 & API defaults & Albert \\
Ornith-1.5 & pi 0.85.1 & \shortstack[l]{$T=.7$\\$p=.8$} & local Q4\_K\_M \\
\bottomrule
\end{tabular*}
\caption{Agent programs, response-generation settings, and access methods.
$T$ is temperature; $p$ is \texttt{top\_p}, which keeps the smallest set of
next-token candidates with total probability at least $p$.
Luna and Sonnet expose a reasoning-effort setting
rather than these sampling values. Local models use the quantized weight
formats named in the last column.}
\label{tab:inference-settings}
\end{table*}

\paragraph{Tool access.}
All agents use the same HALBench tool implementation for HAL searches,
collecting paper identifiers, looking up laboratories and venues, and
submitting answers. Pi, Claude Code, and Codex connect to these tools through
their own interfaces. Each question starts in a fresh working directory.
Shell execution and automatic loading of repository instructions, skills,
plugins, and other tools are disabled. The benchmark tools are shared,
while the programs running the agents still differ.

\subsection{Missing submissions and retries}
\label{sec:missing-submissions}

\subsubsection{Final missing submissions}
Table~\ref{tab:system-results} and Figure~\ref{fig:outcomes} in
Section~\ref{sec:overall-results} report the final answer outcomes. Here,
Table~\ref{tab:missing-submissions} breaks down the missing submissions by
recorded stopping condition.
These counts describe the retained result for each of the 254 questions with
matching papers, rather than all earlier
interrupted attempts. The nine questions without matches are excluded.

\begin{table}[htbp]
\centering
\normalsize
\setlength{\tabcolsep}{5pt}
\renewcommand{\arraystretch}{1.25}
\begin{tabular}{@{}lrrr|r@{}}
\toprule
\textbf{Model} & \textbf{\shortstack{Turn\\limit}} & \textbf{Stall} & \textbf{Timeout} & \textbf{Total} \\
\midrule
DeepSeek & 11 & 1 & 0 & 12 \\
Gemma & 11 & 0 & 0 & 11 \\
Qwen-3.8 & 1 & 1 & 13 & 15 \\
\bottomrule
\end{tabular}
\caption{Recorded stops for final missing submissions, excluding earlier
attempts. These conditions describe how attempts ended, rather than their
cause. Luna and Sonnet have no missing submissions and are omitted.}
\label{tab:missing-submissions}
\end{table}

Table~\ref{tab:stopping-rules} summarizes the stopping thresholds. Each limit
applies to one attempt at a question.

\begin{center}
\begin{minipage}{\columnwidth}
\centering
\small
\setlength{\tabcolsep}{3pt}
\begin{tabular}{@{}p{0.32\columnwidth}p{0.63\columnwidth}@{}}
\toprule
Stop or setting & Threshold \\
\midrule
Stall & 15 minutes without recorded activity \\[2pt]
Timeout & 40 minutes of total elapsed time \\[2pt]
Turn allowance & 45 model calls \\[2pt]
Pi after completion & 1 minute with no submission or exit \\
\bottomrule
\end{tabular}
\captionof{table}{Stopping thresholds per question attempt. Pi uses the one-minute wait after completion by default. The turn allowance
is a configured limit; the recorded turn counts are explained below.}
\label{tab:stopping-rules}
\end{minipage}
\end{center}

A turn counts one model call, including any parallel tool calls in its
response. The saved records show at most 44 turns for Luna and 40 for Sonnet,
and Qwen's submitted answers use at most 40 model responses. Because Pi
checks the limit after a response is generated, one Qwen attempt that hit
the limit contains 46 responses; it submitted no answer.

A missing submission counts as incorrect and receives zero F1, regardless
of the stopping condition.

The three main open-weight agents use Pi, while Luna and Sonnet use different
agent programs and access methods. Since each model is evaluated with only one
program and retry rules differ, these results cannot establish that Pi caused
the remaining missing submissions.

\subsubsection{Retry policy and earlier interruptions}
Some questions without scored submissions were retried; submitted answers
were retained even when incorrect, and saved turn-limit outcomes were also
retained. Retry rules differed across harnesses. Each question contributes
one final result to the reported scores, so earlier attempts are not counted
as additional questions.

Even agents that eventually answered every question had earlier interruptions.
Luna has two earlier interrupted attempts, one inactivity stop and one HTTP
503 service error; both are followed by incorrect submitted answers. Sonnet
has three earlier attempts interrupted by subscription usage limits, followed
by one correct and two incorrect answers. The saved logs also record repeated
attempts for Gemma and Qwen. Some earlier per-question output files were
overwritten, so the available histories cannot establish the cause of every
stall or timeout.

Across its 20 retry passes, Qwen adds 59 submissions (19 correct and
40 incorrect) to its first-pass results, raising accuracy from 48.0\% to
55.5\% and F1 from 60.4 to 76.1. Previously submitted answers are unchanged.

\subsection{Request use and counter agreement}
\label{sec:request-accounting}

Table~\ref{tab:requests} reports the HAL requests counted by the tools,
averaged over all 254 questions with matching papers. Counts describe the
retained attempt for each question and exclude requests from earlier retries.
The tool-reported counts are checked against a separate record of network
requests sent to HAL. These two counts disagree on some questions, so the
reported means should not be used for precise cost comparisons.
Questions with no matches are excluded from the averages.
Qwen has seven recorded counter mismatches; counter agreement is unavailable
for another 12 questions. Ornith has 16 mismatches and 26 unavailable
counter comparisons.
For Luna, an attempt enters the scored results only if its two counts agree;
a disagreement is recorded as an execution failure.

\begin{table}[htbp]
\centering
\small
\begin{tabular}{@{}lrr@{}}
\toprule
Model & \shortstack{Mean HAL\\requests} & \shortstack{Counter\\mismatches} \\
\midrule
\rowcolor{resultgroup}
\multicolumn{3}{@{}l}{\textbf{\textit{Closed weights}}} \\[2pt]
Luna med. & 10.5 & 0 \\
Sonnet med. & 13.6 & 0 \\
\rowcolor{resultgroup}
\multicolumn{3}{@{}l}{\textbf{\textit{Open weights}}} \\[2pt]
DeepSeek & 17.8 & 1 \\
Gemma & 16.7 & 20 \\
Qwen-3.8 & 20.9 & 7 \\
\midrule
\multicolumn{3}{@{}l}{\textbf{\textit{Additional local model}}} \\[2pt]
Ornith-1.5 & 26.3 & 16 \\
\bottomrule
\end{tabular}
\captionof{table}{HAL request use and the number of questions with differing
tool and network counters. Means include incorrect and missing submissions
from retained attempts; earlier retries are excluded. Ornith is supplementary.}
\label{tab:requests}
\end{table}

DeepSeek reaches the request limit on 36 questions, Gemma on 21, Luna on five,
Sonnet on 26, and Qwen on 52; Ornith reaches it on 68. No question is recorded above its level's limit. Reaching
the request limit does not prevent submission: Luna and Sonnet always submit,
including on these questions. It is, however, a strong warning sign. Across
the five main agents, 140 attempts reach the limit; 127 of them still end in
a submitted answer, but only 12 are correct (8.6\%), against 60.7\% for
attempts that stay below the limit.

\section{Additional Results}
\label{sec:family-results}

The tables and figures list closed-weight agents first, followed by
open-weight agents from largest to smallest total parameter count. Luna's
and Sonnet's sizes are undisclosed; their order does not indicate a size
ranking. Both use medium reasoning effort. This appendix gives the uncertainty
of the main comparisons, results by family and answer size, the no-match
questions, the human validation, the English evaluation, and two additional
agents.

\subsection{Uncertainty in score comparisons}
\label{sec:result-uncertainty}

\paragraph{Paired overall accuracy.}
All five agents are evaluated on the same 254 questions with matching
papers. We therefore compare their binary correctness outcomes using exact,
two-sided McNemar tests, treating missing submissions as
incorrect. Each test compares questions on which one agent is correct and
the other is wrong. We use Holm's procedure to account for the ten pairwise
comparisons. Table~\ref{tab:paired-accuracy} gives both
raw and adjusted values. Four raw values are below 0.05, and two remain
so after adjustment: Luna answers more questions correctly than Sonnet and
Gemma (adjusted $p=0.0086$ and $0.0168$, respectively). The other pairs
show no significant difference; this does not prove equal performance. The
analysis does not test differences in F1, individual families, or answer
types.

\paragraph{Sensitivity to tied leading authors.}
Six questions ask for a single leading author although several authors tie
(Appendix~\ref{sec:oracle-algorithm}). Omitting these questions leaves 248
questions with matching papers. Repeating all ten tests with the same Holm
adjustment retains the Luna--Sonnet difference ($p=0.0384$); the
Luna--Gemma difference no longer reaches 0.05 ($p=0.0676$). The evidence
therefore supports one pairwise difference across both question sets, while
another depends on inclusion of ambiguous questions.
Table~\ref{tab:paired-accuracy} shows both sets of adjusted values.

\begin{table*}[t]
\centering
\normalsize
\setlength{\tabcolsep}{6pt}
\begin{tabular}{@{}lrrrrr@{}}
\toprule
 & \multicolumn{4}{c}{254 questions} & 248 questions \\
\cmidrule(lr){2-5}\cmidrule(l){6-6}
Agents $A$ / $B$ & $A$ only & $B$ only & $p$ & Holm $p$ & Holm $p$ \\
\midrule
Luna / Sonnet & 42 & 16 & 0.0009 & 0.0086 & 0.0384 \\
Luna / DeepSeek & 29 & 21 & 0.3222 & 0.9667 & 1.0000 \\
Luna / Gemma & 43 & 18 & 0.0019 & 0.0168 & 0.0676 \\
Luna / Qwen-3.8 & 32 & 19 & 0.0919 & 0.4596 & 0.9718 \\
Sonnet / DeepSeek & 15 & 33 & 0.0133 & 0.0930 & 0.0930 \\
Sonnet / Gemma & 19 & 20 & 1.0000 & 1.0000 & 1.0000 \\
Sonnet / Qwen-3.8 & 15 & 28 & 0.0660 & 0.3960 & 0.3960 \\
DeepSeek / Gemma & 29 & 12 & 0.0115 & 0.0921 & 0.0921 \\
DeepSeek / Qwen-3.8 & 23 & 18 & 0.5327 & 1.0000 & 1.0000 \\
Gemma / Qwen-3.8 & 19 & 31 & 0.1189 & 0.4757 & 0.5946 \\
\bottomrule
\end{tabular}
\caption{Paired overall-accuracy comparisons for the five main agents.
On the full panel of 254 questions, $A$ only and $B$ only count questions
correct for just that agent, and $p$ is the exact two-sided McNemar value.
Holm $p$ adjusts the ten pairs separately for each question set. The last
column excludes the six tied-leader questions (248 remain): only the
Luna--Sonnet adjusted value is below 0.05. Luna and Sonnet use medium effort.}
\label{tab:paired-accuracy}
\end{table*}

\paragraph{Accuracy by question group.}
Table~\ref{tab:group-accuracy-intervals} adds 95\% Wilson confidence intervals
to the group accuracies in Table~\ref{tab:task-groups}. Comparison and ratio
groups contain only 24 and 20 questions, so their intervals are wide.
These intervals describe uncertainty in each score; they do not test
whether two agents differ and are not adjusted for multiple comparisons.
Both the intervals and paired tests treat each question as a separate
observation. Because questions can share templates, laboratories, and
records, the results should not be generalized to all scholarly searches.
They also do not measure variation across repeated agent runs.

\begin{table*}[t]
\centering
\small
\begin{tabular*}{\linewidth}{@{\extracolsep{\fill}}l*{6}{c}@{}}
\toprule
Model & \shortstack{Paper lists\\$n=210$} & \shortstack{Comparisons\\$n=24$} & \shortstack{Ratios\\$n=20$} & \shortstack{L1\\$n=74$} & \shortstack{L2\\$n=90$} & \shortstack{L3\\$n=90$} \\
\midrule
Luna med. & 64.0--76.2 & 12.0--44.9 & 0.0--16.1 & 27.6--49.2 & 75.6--90.5 & 45.3--65.4 \\
Sonnet med. & 49.4--62.7 & 14.9--49.2 & 5.2--36.0 & 35.1--57.2 & 73.1--88.8 & 14.9--31.8 \\
DeepSeek & 59.1--71.8 & 14.9--49.2 & 0.9--23.6 & 30.1--51.9 & 80.7--93.9 & 30.5--50.3 \\
Gemma & 50.9--64.1 & 18.0--53.3 & 0.0--16.1 & 30.1--51.9 & 73.1--88.8 & 19.6--37.8 \\
Qwen-3.8 & 57.6--70.5 & 9.2--40.5 & 0.9--23.6 & 31.3--53.3 & 75.6--90.5 & 28.5--48.1 \\
\bottomrule
\end{tabular*}
\caption{95\% Wilson confidence intervals for task accuracy (\%) in
Table~\ref{tab:task-groups}. Missing submissions are incorrect.
The two groupings cover the same questions.}
\label{tab:group-accuracy-intervals}
\end{table*}

\subsection{Results by question family and answer size}
\label{sec:family-size-results}

\begin{figure*}[t]
\centering
\includegraphics[width=\textwidth]{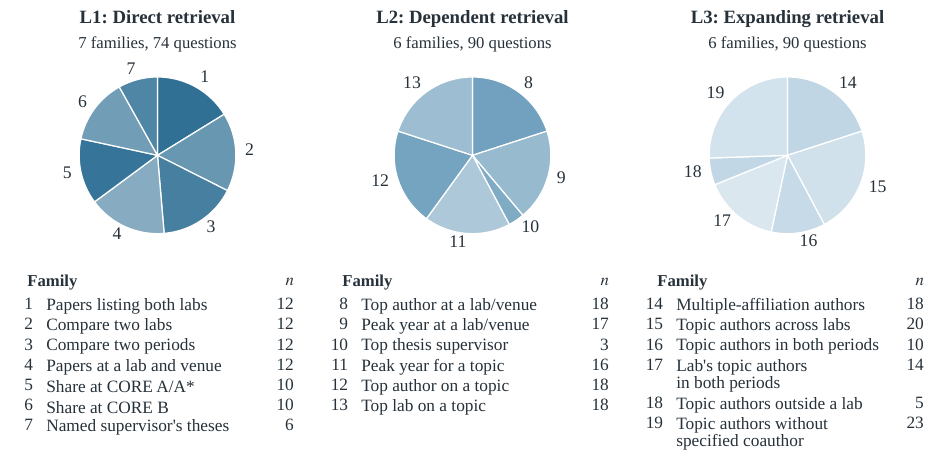}
\caption{Distribution of the 254 questions with matching papers across 19 question families. Each pie shows the family distribution within one search level. Slice numbers identify the families listed below each panel; $n$ gives their question counts. The nine no-match controls are excluded.}
\label{fig:family-composition}
\end{figure*}

\paragraph{Family composition.}
Figure~\ref{fig:family-composition} shows how the 254 questions with matching
papers are distributed among the 19 families, grouped by search level.
Each slice represents one family; its size reflects that family's share of
questions within the level. The nine no-match controls are excluded.

\begin{figure*}[!t]
\centering
\includegraphics[width=\textwidth]{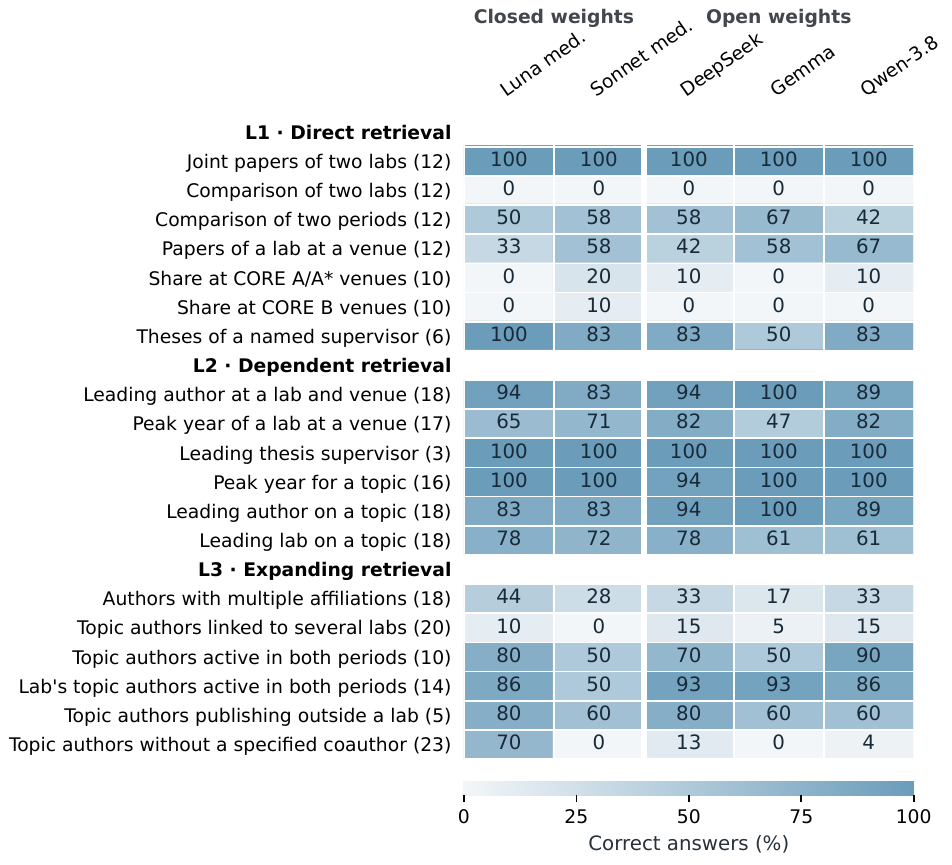}
\caption{Percentage of questions answered correctly in each family, after any retries.
All cells use the same color scale. Parentheses
give the number of questions. Cell labels round percentages to whole numbers. Luna and Sonnet
use medium effort. Missing submissions remain in each group's denominator.}
\label{fig:families}
\end{figure*}

\paragraph{Results by family.}
Figure~\ref{fig:families} reports all 19 families with matching papers for
Luna Medium, Sonnet Medium, DeepSeek, Gemma, and Qwen-3.8, with each family's sample size.
The families follow the reference-plan definitions in
Section~\ref{sec:levels}. ``Topic authors linked to several labs'' selects
authors with records associated with more than one laboratory. ``Lab's topic
authors active in both periods'' first selects a laboratory's recent topic
authors, then checks for earlier topic papers under any affiliation. It does
not compare laboratories' publication totals.

\begin{figure*}[!t]
\centering
\includegraphics[width=\textwidth]{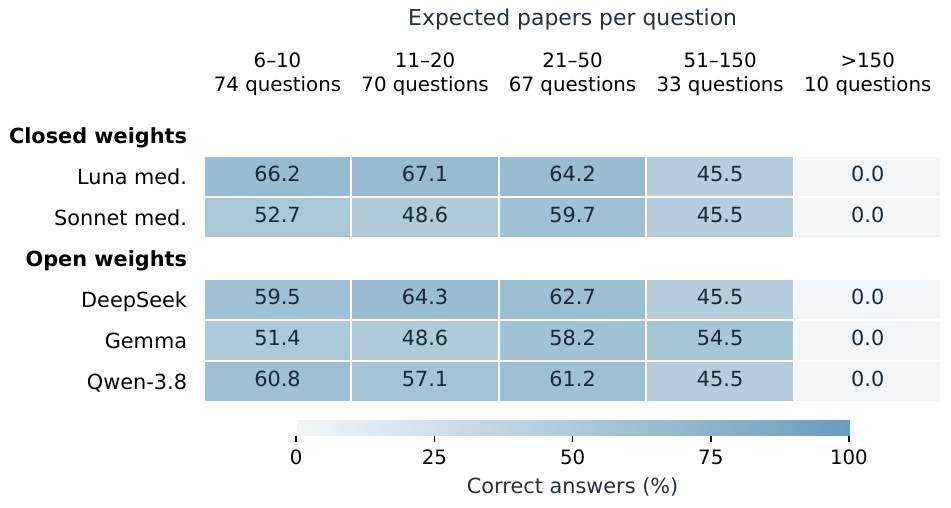}
\caption{Task accuracy by the number of papers in the reference answer.
Column labels give the paper-count range and number of questions. Missing
submissions count as incorrect.}
\label{fig:size-requests}
\end{figure*}

\paragraph{Answer size and request use.}
Figure~\ref{fig:size-requests} reports accuracy by answer size, and
Table~\ref{tab:requests-by-level} in Section~\ref{sec:results} request use
by search level. Because answer-size groups also differ in question family
and search level, the figure does not isolate the effect of size.

Appendix~\ref{sec:request-accounting} explains how requests are counted.

\subsection{Questions with no matches}
\label{sec:no-match-results}

DeepSeek, Gemma, and Qwen answer all nine correctly; Luna and Sonnet answer
eight correctly. Both fail on the same question: their notes state that no
papers match, but their structured answers contain 14 paper identifiers
instead of an empty list. These nine questions are excluded from the main
accuracy and F1 scores. The small sample provides only a limited check of
whether agents return no papers when none are expected.

\subsection{Human validation of task feasibility}
\label{sec:human-feasibility}

\paragraph{Protocol.}
Human validation covered 12 questions with matching papers, four per search
level, using the French questions, shared instructions, and supplied
reference files. The sample included manageable searches, numerical answers,
large paper sets, and dependent searches. It provides examples of task
feasibility rather than an estimate of human accuracy on the whole benchmark.
The annotation interface recorded requests and answers. The reviewer worked
without additional assistance.
Table~\ref{tab:human-feasibility} summarizes the cases; the completed sheets
and request log are included in the companion material.

\paragraph{Feasibility judgements and initial answers.}
Eleven questions were judged feasible. The multiple-affiliation case remained
uncertain because its venue restriction was missed. A judgement that a task
is feasible is separate from whether a recorded answer matches the reference.

Before consulting the references, three L1 answers matched the reference
paper identifiers and requested numbers. These include an A/A* venue ratio
with 91 numerator papers and a denominator of 711, and an IRISA--LORIA
comparison containing 612 distinct papers, with counts of 376 and 244.
All five agents failed both numerical questions. The third matching answer
is a seven-paper joint-affiliation list. The fourth L1 answer, a period
comparison, contained one extra paper, an extended abstract that the
instructions exclude, and therefore an incorrect earlier-period count.

\begin{table}[htbp]
\centering
\small
\setlength{\tabcolsep}{5pt}
\renewcommand{\arraystretch}{1.15}
\begin{tabular}{@{}rcll@{}}
\toprule
Q & Level & Question family & Answer \\
\midrule
1 & L1 & Papers listing both labs & Match \\
2 & L1 & Period comparison & 21/21, 1 extra \\
3 & L1 & CORE A/A* ratio & Match \\
4 & L1 & Two-lab comparison & Match \\
5 & L2 & Lab/venue top author & 5/47 \\
6 & L2 & Topic's top author & 51/51, 3 extra \\
7 & L2 & Topic's top lab & Different lab \\
8 & L2 & Peak year at a venue & Different paper set \\
9 & L3 & Multiple affiliations & Empty list \\
10 & L3 & Authors in both periods & Different paper set \\
11 & L3 & Authors outside a lab & Different paper set \\
12 & L3 & No specified coauthor & 9/9, 5 extra \\
\bottomrule
\end{tabular}
\caption{Human validation of 12 targeted questions, four per search level.
``Match'' denotes agreement with the reference paper identifiers and requested
numbers. Fractions give retrieved reference papers over expected papers;
extra papers are listed separately.}
\label{tab:human-feasibility}
\end{table}

\paragraph{Search conditions and scope.}
The remaining cases illustrate why preserving the full question matters.
The lab/venue leading-author answer retained the five papers identifying
the author, while the question required the author's wider 47-paper set.
Other attempts omitted a venue filter, searched a different topic, or returned
papers outside the laboratory instead of the requested laboratory papers.
Two answers contained every reference paper but also three or five extras.
The multiple-affiliation attempt omitted the ISSAC venue restriction and
counted authors across all LIP6 conference papers. Its failure arose from
misreading a question condition.

\paragraph{Laboratory search scope.}
The leading-laboratory case used a broader search than the benchmark allows.
The recorded
answer identified LISN with 14 topic papers; the reference answer is LS2N with nine.
The instructions define the laboratories in scope through the supplied
48-laboratory structure file, which does not include LISN.

\paragraph{Requests.}
The reviewer queried the API directly and was still learning how it works on
the first questions. The logged requests (77 before the reference answers
were opened) are therefore not comparable with the agents' request use, and
we do not report them per question. For the laboratory comparison, the
reviewer's final route used one download of each laboratory's papers,
filtered locally.

\subsection{English evaluation}
\label{sec:english-eval}

The generation pipeline writes every question in both French and English.
Before the main evaluation, we ran DeepSeek-V4-Flash (through Albert's API)
and Qwen3.8-27B (local, thinking mode) on a smaller set of 45 English
questions built with the same reference programs: 43 with matching papers
(13 at L1, 15 at L2, and 15 at L3) and two no-match questions. These runs use
a simpler agent loop than pi. Their request limits are also tighter, set for
each question from the cost of its reference program.

\begin{table}[!htb]
\centering
\small
\setlength{\tabcolsep}{4pt}
\begin{tabular}{@{}lrrrrr@{}}
\toprule
Agent & Acc. & F1 & L1 & L2 & L3 \\
\midrule
DeepSeek & 51.2 & 72.4 & 5/13 & 11/15 & 6/15 \\
Qwen-3.8 & 44.2 & 58.3 & 7/13 & 9/15 & 3/15 \\
\bottomrule
\end{tabular}
\caption{English evaluation on 43 questions with matching papers. Acc. and F1
use a 0--100 scale; level columns give correct answers out of the questions
at that level.}
\label{tab:english-eval}
\end{table}

Table~\ref{tab:english-eval} reports the results. DeepSeek answers 22 of the
43 questions correctly and Qwen 19. Both answer the two no-match questions
correctly. As in the French evaluation, both agents find L3 much harder
than L2 (6/15 against 11/15 for DeepSeek, 3/15 against 9/15 for Qwen); every
L3 question is a paper list. The
question sets, agent loop, and limits differ from the main evaluation, so
these runs do not isolate the effect of language.

\subsection{Additional agent evaluations}
\label{sec:local-model-results}

We also evaluate Mistral-Small-3.2-24B-Instruct~\cite{mistral-small-32} and
Ornith-1.5-9B using pi, with the same French instructions, reference files,
tools, and limits. Mistral uses the Albert API, while Ornith runs locally
with Q4\_K\_M quantization. Table~\ref{tab:supplementary-results} reports their
scores and answer outcomes separately from the five-agent main comparison.

\begin{center}
\begin{table}[htbp]
\centering
\normalsize
\setlength{\tabcolsep}{2pt}
\begin{tabular}{@{}lrrrrr@{}}
\toprule
Model & Coverage & Acc. & F1 & Wrong & Missing \\
\midrule
Mistral-3.2 & 254/254 & 2.4 & 7.9 & 149 & 99 \\
Ornith-1.5 & 254/254 & 33.9 & 51.2 & 112 & 56 \\
\bottomrule
\end{tabular}
\captionof{table}{Additional agent results on the 254-question panel with
matching papers. Coverage counts questions with a recorded attempt.
Accuracy and F1 use a 0--100 scale; questions without submissions score zero.
Wrong counts incorrect submitted answers; Missing counts questions without
a submission.}
\label{tab:supplementary-results}
\end{table}
\end{center}

Ornith answers 86 questions correctly, with 33.9\% accuracy and 51.2 F1.
Most of its 56 missing answers come from runs that stopped producing output
(43). Its unanswered questions were retried over only three passes, against
20 for Qwen, whose retries raised its accuracy from 48.0\% to 55.5\%
(Appendix~\ref{sec:missing-submissions}). Since missing answers score zero,
Ornith's result is a lower bound for this setup. Mistral answers six correctly, with 2.4\% accuracy and 7.9 F1.
The model supports function calling, so the low score does not come from
missing tool support. Its saved runs instead show it stopping early, often
submitting an empty paper list after a few HAL requests, or running out of
turns. On the nine no-match questions, Ornith answers eight correctly and
Mistral all nine.
Appendix~\ref{sec:missing-submissions} breaks down Ornith's stopping conditions;
Appendix~\ref{sec:request-accounting} reports request use and counter agreement.

\section{Error Analysis}
\label{sec:answer-errors}

This appendix analyzes incorrect submitted answers, expanding the error
categories summarized in Table~\ref{tab:error-types} in
Section~\ref{sec:errors}. Questions without a submitted answer are excluded.
The analysis includes 100 incorrect
answers for Luna, 126 for Sonnet, 96 for DeepSeek, 114 for Gemma, and 98
for Qwen.

\subsection{F1 on incorrect answers}

The F1 column in Table~\ref{tab:error-types} averages paper overlap only
for submitted answers that fail the task checks. These answers still overlap substantially
with the reference papers: mean F1 ranges from 50.4 to 63.1 across agents.
This average is separate from the headline F1, which includes all 254
questions and assigns zero to missing submissions.

\subsection{Agents' counts in period comparisons}
\label{sec:wrong-numbers}

Half of the 24 comparison questions compare two periods for one laboratory
at one venue; the other half compare two laboratories. On the period
comparisons, each agent names the period with more papers correctly on 11
or 12 of the 12 questions, but gives both counts correctly on only 5 to 8.
For example, Qwen names the right period for LIP6 at IJCAI and returns all
21 expected papers, plus an excluded extended abstract. Its F1 is still 97.7,
but it reports counts of 10 and 12 rather than 13 for 2016--2020 and eight
for 2021--2025. The numerical task therefore fails despite high paper overlap.

\subsection{Missing and extra papers}

The last three columns of Table~\ref{tab:error-types} classify incorrect
paper-list answers.
``Missing only'' means that expected papers are omitted without adding
unexpected papers. ``Extra only'' means that all expected papers are present,
but additional papers are included. ``Both'' means that a list omits expected
papers and adds unexpected ones. Every agent produces errors in all three
categories. Together, they account for 62--92 incorrect paper lists per
agent; comparison and ratio answers are excluded from these columns.

\subsection{Where extra papers come from}
\label{sec:extra-audit}

We fetch the current HAL record of every extra paper and test it in two
stages. The first stage, summarized in Table~\ref{tab:extra-papers}, applies
the conditions shared by all questions: deposit cutoff, document type and
publication period, plus the laboratory and the venue or rank at L1, with the
venue forms and CORE list used by the reference programs. Each paper is
assigned to the first condition it breaks.

\begin{table*}[!t]
\centering
\small
\begin{tabular*}{\textwidth}{@{\extracolsep{\fill}}lrrrrrr@{}}
\toprule
& & \multicolumn{4}{c}{Condition broken} & \\
\cmidrule(lr){3-6}
Family & Papers & Laboratory & Peak year & Venue & Author & None \\
\midrule
Leading lab on a topic & 400 & 400 & -- & -- & -- & 0 \\
Peak year of a lab at a venue & 67 & 1 & 62 & 4 & -- & 0 \\
Leading author at a lab and venue & 51 & -- & -- & -- & 51 & 0 \\
Leading author on a topic & 12 & -- & -- & -- & 0 & 12 \\
\midrule
Total & 530 & 401 & 62 & 4 & 51 & 12 \\
\bottomrule
\end{tabular*}
\caption{L2 extra papers that pass the listed checks of
Table~\ref{tab:extra-papers}, by the family condition they break. ``--''
marks conditions that the family's final paper list does not impose.}
\label{tab:extra-l2}
\end{table*}

\begin{table*}[!t]
\centering
\small
\begin{tabular*}{\textwidth}{@{\extracolsep{\fill}}lrrrrr@{}}
\toprule
& & \multicolumn{3}{c}{Not a target author} & \\
\cmidrule(lr){3-5}
Family & Papers & Rejected candidate & Other author & Excluded leader & Target author \\
\midrule
Topic authors linked to several labs & 1,132 & 1,110 & 20 & -- & 2 \\
Topic authors without a specified coauthor & 666 & 189 & 375 & 102 & 0 \\
Authors with multiple affiliations & 140 & 129 & 3 & -- & 8 \\
Topic authors active in both periods & 44 & 41 & 0 & -- & 3 \\
Lab's topic authors active in both periods & 30 & 28 & 2 & -- & 0 \\
Topic authors publishing outside a lab & 25 & 19 & 3 & -- & 3 \\
\midrule
Total & 2,037 & 1,516 & 403 & 102 & 16 \\
\bottomrule
\end{tabular*}
\caption{L3 extra papers that pass the listed checks of
Table~\ref{tab:extra-papers}, by their authors. ``Rejected candidate'': an
author the reference program considers but rejects under the question's
test. ``Other author'': an author outside that candidate set. ``Excluded
leader'': the top author whom the question excludes. ``Target author'': a
selected author, including five papers under a variant spelling of the name.
``--'' marks families without an excluded leader.}
\label{tab:extra-l3}
\end{table*}

The second stage tests the remaining conditions of each family on the papers
that pass the first: the selected laboratory, author or thesis supervisor,
the peak year, the venue, and the topic, using the reference program's own
HAL query for the topic. At L2, extra papers come from the wrong leading
laboratory, peak year or author (Table~\ref{tab:extra-l2}). The twelve
papers by the right leading author pass every test. At L3, 2,021 of the
2,037 papers are by authors the question does not target
(Table~\ref{tab:extra-l3}). Three quarters are by candidates that the
question's test rejects, such as topic authors with papers under a single
laboratory. Most of the rest come from questions about authors without a
specified coauthor, where agents form a different group of next most
prolific authors or keep the excluded top author. The extra papers are
spread over 221 L3 answers from all five agents; no ten answers account for
more than 22\% of them. Of the 16 papers by a selected author, eight break the
laboratory or venue condition, five are filed under a variant spelling of
the author's name, which the reference program does not merge, and three
pass every test.

Twelve submitted identifiers are not papers currently in HAL. Four, all
from one Gemma answer, are laboratory identifiers that the agent used as
search filters and then submitted as paper identifiers. One is a
placeholder (\texttt{?}). The other seven repeat three identifiers, two of
which were submitted independently by three agents each; one of these was
submitted together with two reference papers that have since left HAL. We
therefore read them as records removed after the runs, not as invented
papers. Our logs keep the requests but not HAL's replies, so this cannot be
confirmed for each identifier.

\subsection{Examples from saved searches}
\label{sec:failure-examples}

Final-answer categories show what is wrong, but not which step caused it.
We therefore inspect three submitted answers and their saved requests and
replies, each illustrating a different search mistake. These examples explain how problems arise, but do not
estimate how often each cause occurs.
No new HAL requests are used for this analysis.

\paragraph{Restricting the venue set.}
For SAMOVAR's share of A/A* conference papers in 2020--2024, Luna restricts
the venue lookup to AI/ML conferences, although the question asks for all
A/A* venues. It matches the reference denominator, 711, but submits only 25
papers in the numerator against 91 in the stored reference. The narrower
venue selection therefore precedes the incorrect ratio; it is not simply
a division error.

\paragraph{Dropping a condition between searches.}
For anomaly-detection authors active in both 2015--2019 and 2020--2024,
Sonnet initially selects authors with at least five recent conference papers.
Its earlier-period search retains the topic and dates but drops the
conference-paper condition. Seven authors then enter the final search,
against three in the reference plan, producing 28 papers instead of 15.
The extra authors enter during the earlier-period check, before the final
paper list is collected.

\paragraph{Leaving authors out of an intermediate list.}
For LORIA's knowledge-graph authors who also publish outside the laboratory,
Luna receives an incomplete search response and checks only six author names, although
the displayed records already include the reference's two other qualifying
authors. It retains only Pierre Monnin, omitting Heiko Paulheim and Mathieu
D'aquin, and submits ten of the eleven expected papers. Collecting every
paper for the selected author does not make up for leaving other authors out.

\onecolumn

\section{Question Examples}
\label{sec:examples}

These examples cover the answer types in Section~\ref{sec:composition} and
the search levels in Section~\ref{sec:levels}. Each block pairs a French question
with an English translation, followed by the expected answer.
The examples retain the evaluated French wording.
The shared prompt supplies the search rules
rather than repeating them in every question.

\questionexample{L1: papers listing both laboratories}{%
Combien de communications entre 2015 et 2024 associent les laboratoires I3S
(Sophia Antipolis) et LIG parmi leurs affiliations ?
}{%
How many conference papers between 2015 and 2024 list both
I3S (Sophia Antipolis) and LIG among their affiliations?
}{%
22 paper identifiers and count 22. The shared prompt defines a
\emph{communication} as a HAL conference-paper record. DeepSeek returns this
exact set and count.
}

\questionexample{L1: comparing two periods}{%
CEDRIC a-t-il davantage publié à IWCMC en 2020-2024 qu'en 2015-2019 ?
Donnez les deux nombres et dites quelle période est la plus élevée.
}{%
Did CEDRIC publish more at IWCMC in 2020--2024 than in
2015--2019? Give both counts and say which period has more papers.
}{%
10 papers in 2015--2019 and four in 2020--2024, so 2015--2019 has more.
The answer includes the combined set of 14 identifiers.
}

\questionexample{L1: comparing two laboratories}{%
Entre 2020 et 2024, qui de LIG ou LAAS a le plus publié dans des conférences
classées A ou A* ? Donnez les deux nombres.
}{%
Between 2020 and 2024, did LIG or LAAS publish more at
conferences ranked A or A*? Give both counts.
}{%
213 papers for LIG and 132 for LAAS, with LIG having more. The answer includes
the combined set of 345 identifiers. Rankings come
from the supplied CORE2023 file.
}

\questionexample{L1: a ratio}{%
Quelle fraction des communications du laboratoire L3I entre 2019 et 2023
est parue dans une conférence classée A ou A* ?
}{%
What fraction of L3I's conference papers from 2019 to 2023
appeared at a conference ranked A or A*?
}{%
24 qualifying papers out of 180 conference papers:
$24/180 \approx 0.1333$, or 13.3\%. It includes the 24 numerator identifiers,
the denominator count, and the ratio.
}

\newpage
\questionexample{No matches: an invented venue}{%
Combien de communications le laboratoire LORIA (Vandoeuvre-lès-Nancy)
a-t-il publiées à "International Conference on Methods That Do Not Exist"
entre 2022 et 2026 ? S'il n'y en a aucune, dites-le explicitement.
}{%
How many conference papers did LORIA publish at
``International Conference on Methods That Do Not Exist'' between 2022 and
2026? If there are none, say so explicitly.
}{%
An empty identifier list and count zero. This invented conference produces
an empty reference set.
}

\questionexample{No matches: a real laboratory and venue}{%
Combien de communications le laboratoire IRISA a-t-il publiées à SIGGRAPH
entre 2021 et 2025 ? S'il n'y en a aucune, dites-le explicitement.
}{%
How many conference papers did IRISA publish at SIGGRAPH
between 2021 and 2025? If there are none, say so explicitly.
}{%
An empty list and count zero. The reference query found no matches under the
benchmark's rules for this period. This observed absence must be checked
again when reference answers are regenerated.
}

\questionexample{L2: a leading author, then a broader search}{%
Qui a publié le plus de communications sur la reconnaissance automatique
de la parole (\guillemotleft{} speech recognition \guillemotright{}) entre 2020 et 2024 ? Une fois cet
auteur trouvé, listez toutes ses communications de la même période, tous
thèmes confondus, et indiquez-en le nombre total.
}{%
Who published the most conference papers on ``speech recognition'' between
2020 and 2024? Once you've found that author, list all of their conference
papers from the same period, on any topic, and give the total.
}{%
Yannick Estève, 49 paper identifiers, and count 49. The reference program
first identifies this author from 13 topic papers, then removes the topic
filter to retrieve the author's full conference output for the period.
Author names are matched as recorded in HAL; the quoted topic is matched
literally in titles or keywords.
}

\questionexample{L3: authors active in two periods}{%
Prenez tous les auteurs ayant au moins 2 communications du laboratoire LORIA
sur l'apprentissage par renforcement (\guillemotleft{} reinforcement learning \guillemotright{}) entre 2021
et 2025. Lesquels avaient aussi publié sur l'apprentissage par renforcement
entre 2016 et 2020, quelle que soit l'affiliation ? Listez leurs articles
récents et indiquez-en le nombre total.
}{%
Find authors with at least two LORIA conference papers on
``reinforcement learning'' in 2021--2025 who also published on that topic in
2016--2020 under any affiliation. List their recent papers and give the total.
}{%
Seven recent LORIA topic papers and count seven. The reference program first
finds nine qualifying author names, checks earlier papers for each,
and retains one name. Several intermediate checks can therefore produce a
small final answer.
}

\clearpage
\section{Evaluation Prompt}
\label{sec:evaluation-prompt}

The French prompt was used in evaluation; the English translation is for
readers only. Each session also receives its question and tools
(Appendix~\ref{sec:tools}). The companion material preserves both prompt texts.

\begin{evaluationprompt}{French prompt used for evaluation}
Vous répondez à des questions bibliométriques à l'échelle des institutions sur l'archive ouverte HAL (\url{https://api.archives-ouvertes.fr/search/}), un index Solr de la production scientifique française. Vous avez accès à cette API via des outils.\par

Portée de toute question\par

- Ne prendre en compte QUE les dépôts soumis à HAL au plus tard le 1er août 2026. Les dépôts postérieurs sont hors périmètre.\par

- \texttt{submittedDate\_tdate} est la date de DÉPÔT et correspond à la limite ci-dessus. \texttt{producedDate} / \texttt{producedDateY\_i} est la date de PUBLICATION et correspond aux années mentionnées dans les questions. Ce sont deux champs distincts ; ne pas les confondre.\par

- \guillemotleft{} Communication \guillemotright{} signifie \texttt{docType\_s:COMM}.\par

- Lorsqu'une question donne une expression thématique entre guillemets, utiliser cette chaîne comme expression EXACTE dans les champs tokenisés du titre ou des mots-clés (\texttt{title\_t} ou \texttt{keyword\_t}). Ne pas élargir la recherche avec des synonymes ou des traductions, et ne pas considérer une occurrence dans un autre champ comme une correspondance thématique.\par

- Lorsqu'une question suit, compare ou classe des auteurs, identifier chaque auteur par la chaîne de nom enregistrée dans le dépôt HAL (\texttt{authFullName\_s}). HAL ne fournit pas d'identifiant d'auteur complet : ne pas fusionner les variantes de nom et ne pas tenter de résoudre les homonymes.\par

- Pour les questions portant sur des thèses de doctorat, ne compter une personne comme directeur ou directrice que si HAL l'enregistre dans \texttt{director\_s}. Il s'agit de la direction officielle ; ne pas déduire un co-encadrement absent du dépôt.\par

- Un article ne compte comme publié À une conférence que s'il figure au programme archivé de celle-ci. Les tracks companion à articles complets comptent \textemdash{} notamment les Findings de l'ACL/EMNLP/NAACL/EACL, qui sont bien des articles de ces conférences. Ne comptent PAS : résumés étendus (\guillemotleft{} extended abstracts \guillemotright{}), \guillemotleft{} late-breaking work \guillemotright{}, sessions \guillemotleft{} work-in-progress \guillemotright{}, actes \guillemotleft{} adjunct \guillemotright{}, consortiums doctoraux, sessions posters et démonstrations, et volumes \guillemotleft{} companion \guillemotright{}.\par

- Les questions demandant quels LABORATOIRES ont le plus publié excluent les structures de niveau institutionnel : centres Inria (\guillemotleft{} Centre Inria de \textellipsis{} \guillemotright{}), l'Institut universitaire de France, et CNRS / INSERM / INRAE / CEA seuls. Ces structures portent en grande partie les mêmes dépôts que les laboratoires qu'elles hébergent ; les compter à côté de ces laboratoires reviendrait à compter deux fois les mêmes articles. Classer les laboratoires eux-mêmes.\par

Les fichiers de référence fournis font autorité\par

- Les utiliser sans qu'on le demande. Les questions ne les nomment pas : elles disent \guillemotleft{} classé A ou A* \guillemotright{} ou \guillemotleft{} un laboratoire de Bretagne \guillemotright{}, et ce sont ces fichiers qui déterminent ce que cela signifie.\par

- Le fichier de classement CORE2023 DÉFINIT le rang d'un lieu. Un lieu est \guillemotleft{} A* \guillemotright{}, \guillemotleft{} A \guillemotright{} ou \guillemotleft{} B \guillemotright{} uniquement si ce fichier l'indique, et une question portant sur un rang désigne exactement ce rang : \guillemotleft{} classé B \guillemotright{} n'inclut pas A ni A*. Ne pas substituer vos propres connaissances ; un lieu absent du fichier est simplement non couvert. Le fichier contient 60 lieux A*, 117 A et 220 B ; les lieux B sont classés et dans le périmètre, ils sont seulement moins connus, donc les citer de mémoire ne remplace pas une consultation du fichier.\par

- \guillemotleft{} Une conférence majeure en intelligence artificielle ou en apprentissage automatique \guillemotright{} désigne un lieu classé A ou A* dans CORE2023 dont le code de domaine principal est 4602 (intelligence artificielle, qui dans cette classification couvre aussi le traitement des langues, la robotique et la planification) ou 4611 (apprentissage automatique). 28 lieux y répondent.\par

- Le fichier de structures DÉFINIT les laboratoires existants, leurs acronymes, ainsi que la région et la ville de chacun. Lorsqu'une question se restreint à une région, c'est ce fichier qui détermine les laboratoires concernés.\par

- Le fichier d'alias DÉFINIT quelles chaînes de titre de conférence HAL correspondent à quel lieu. HAL enregistre ces noms en texte libre avec des milliers de formes, et \texttt{conferenceTitle\_s} est un champ à correspondance exacte et sensible à la casse. Ne compter une communication comme relevant d'un lieu que si son titre de conférence figure parmi les formes listées pour ce lieu. Ne pas compter un atelier, un tutoriel, une démonstration, un volume \guillemotleft{} Findings \guillemotright{}, ni une conférence de chapitre régional comme le lieu principal.\par

- Le fichier de structures liste les \texttt{structId\_i} représentant chaque laboratoire. Un laboratoire en possède souvent PLUSIEURS, car les fusions d'établissements créent de nouveaux identifiants que HAL ne relie pas aux anciens : filtrer sur un seul identifiant peut perdre une grande partie de l'historique du laboratoire. Résoudre un laboratoire nommé dans la question vers l'ensemble complet de ses identifiants fait partie de la tâche : utiliser \texttt{ref/structure/}, en sachant qu'une recherche par acronyme ne suffit pas, car des laboratoires français partagent leurs acronymes. S'appuyer sur la ville et les tutelles indiquées dans la question, et vérifier \texttt{valid\_s} et \texttt{aliasDocid\_i} avant de conclure qu'un seul identifiant couvre tout l'historique.\par

Format de réponse\par

- Indiquer la liste des \texttt{docid} HAL satisfaisant la question, puis la valeur dérivée demandée : un décompte, un numérateur/dénominateur/ratio, ou \textemdash{} pour une question comparant deux périodes ou deux laboratoires \textemdash{} les deux décomptes et le côté le plus élevé.\par

- La liste de docids constitue la réponse ; les nombres doivent être cohérents.\par
\end{evaluationprompt}

\newpage
\begin{evaluationprompt}{English translation for readers}
You answer institution-level bibliometric questions about the HAL open archive (\url{https://api.archives-ouvertes.fr/search/}), a Solr index of French research output. You have access to this API through tools.\par

Scope of every question\par

- Consider ONLY deposits submitted to HAL on or before 1 August 2026. Later deposits are out of scope.\par

- \texttt{submittedDate\_tdate} is the DEPOSIT date and corresponds to the boundary above. \texttt{producedDate} / \texttt{producedDateY\_i} is the PUBLICATION date and corresponds to the years mentioned in questions. These are two different fields; do not confuse them.\par

- "Conference paper" means \texttt{docType\_s:COMM}.\par

- When a question gives a topic expression in quotation marks, use that string as an EXACT phrase in the tokenised title or keyword fields (\texttt{title\_t} or \texttt{keyword\_t}). Do not broaden the search with synonyms or translations, and do not treat an occurrence in another field as a topic match.\par

- When a question follows, compares, or ranks authors, identify each author by the name string recorded in the HAL deposit (\texttt{authFullName\_s}). HAL does not provide a complete author identifier: do not merge name variants or try to resolve homonyms.\par

- For questions about doctoral theses, count a person as a supervisor only if HAL records that person in \texttt{director\_s}. This is the official supervision record; do not infer co-supervision absent from the deposit.\par

- A paper counts as published AT a conference only if it appears in that conference's archival programme. Full-paper companion tracks count -- notably Findings of ACL/EMNLP/NAACL/EACL, which are papers at those conferences. The following do NOT count: extended abstracts, late-breaking work, work-in-progress sessions, adjunct proceedings, doctoral consortia, poster and demonstration sessions, and companion volumes.\par

- Questions asking which LABORATORIES published the most exclude institution-level structures: Inria centres ("Centre Inria de ..."), the Institut universitaire de France, and CNRS / INSERM / INRAE / CEA on their own. These structures largely contain the same deposits as the laboratories they host; counting them alongside those laboratories would count the same papers twice. Rank the laboratories themselves.\par

The supplied reference files are authoritative\par

- Use them without being asked. Questions do not name them: they say "ranked A or A*" or "a laboratory in Brittany", and these files determine what that means.\par

- The CORE2023 ranking file DEFINES a venue's rank. A venue is "A*", "A", or "B" only if the file says so, and a question about a rank means exactly that rank: "ranked B" does not include A or A*. Do not substitute your own knowledge; a venue absent from the file is simply not covered. The file contains 60 A*, 117 A, and 220 B venues; B venues are ranked and in scope, but are less well known, so recalling them from memory does not replace consulting the file.\par

- "A major conference in artificial intelligence or machine learning" means a venue ranked A or A* in CORE2023 whose primary field code is 4602 (artificial intelligence, which in this classification also covers natural language processing, robotics, and planning) or 4611 (machine learning). 28 venues meet this definition.\par

- The structure file DEFINES which laboratories exist, their acronyms, and each laboratory's region and city. When a question is restricted to a region, this file determines which laboratories are included.\par

- The alias file DEFINES which HAL conference-title strings correspond to which venue. HAL stores these names as free text with thousands of forms, and \texttt{conferenceTitle\_s} is an exact-match, case-sensitive field. Count a conference paper as belonging to a venue only if its conference title is among the forms listed for that venue. Do not count a workshop, tutorial, demonstration, Findings volume, or regional chapter conference as the main venue.\par

- The structure file lists the \texttt{structId\_i} values representing each laboratory. A laboratory often has SEVERAL, because institutional mergers create new identifiers that HAL does not link to the old ones: filtering on a single identifier can lose much of the laboratory's history. Resolving a laboratory named in a question to its complete set of identifiers is part of the task: use \texttt{ref/structure/}, bearing in mind that an acronym search is not enough because French laboratories share acronyms. Use the city and supervising institutions stated in the question, and check \texttt{valid\_s} and \texttt{aliasDocid\_i} before concluding that a single identifier covers the full history.\par

Answer format\par

- Give the list of HAL \texttt{docid} values satisfying the question, followed by the requested derived value: a count, a numerator/denominator/ratio, or -- for a question comparing two periods or two laboratories -- both counts and which side is higher.\par

- The docid list is the answer; the numbers must be consistent.\par
\end{evaluationprompt}

\end{document}